\documentclass[11pt]{article}

\usepackage[margin=1in]{geometry}
\usepackage{natbib}
\usepackage{hyperref}

\usepackage{times}
\usepackage{latexsym}

\usepackage[T1]{fontenc}

\usepackage[utf8]{inputenc}

\usepackage{microtype}

\usepackage{inconsolata}

\usepackage{graphicx}
\usepackage{amsmath}
\usepackage{amssymb}
\usepackage{amsthm}
\newtheorem{proposition}{Proposition}
\usepackage{booktabs}
\usepackage{multirow}
\usepackage{array}

\usepackage{algorithm}
\usepackage{algorithmic}

\usepackage{xcolor}

\title{Few Seeds Are Not Enough: Prompt Expansion for Speculative Drafter Adaptation}

\author{Jianghao Wu \and Kecheng Chen \and Ziru Liu \and Daniel F. Schmidt \and Jianfei Cai \and Yasmeen George \\
\small Correspondence: \texttt{jianghao.wu@monash.edu}, Monash University}

\begin{document}
\maketitle
\begin{abstract}
Adapting speculative draft models to a new workload typically assumes access to abundant in-domain prompts or continuing user traffic. We study a cold-start regime in which only a few real prompts are available and ask whether on-policy adaptation can compensate for this prompt scarcity. We find that it cannot fully compensate: repeatedly sampling more target responses from the same prompts quickly saturates, whereas increasing the number of distinct prompts consistently improves adaptation. Gradient analysis reveals substantially greater redundancy among responses to the same prompt than across different prompts, while a simple hierarchical model captures the diminishing returns of response resampling and predicts the relative effectiveness of prompt–response allocations.
These findings motivate expanding prompt support rather than merely increasing response multiplicity. We show that several synthetic prompt-generation strategies substantially improve few-seed drafter adaptation, indicating that the benefit is not specific to one generator. We further introduce a simple target-driven pairwise composition method that recombines scarce real prompts into new in-domain adaptation experience without changing the drafter objective or serving procedure. Across four domains, using only \(16\) real seed prompts, the method matches or exceeds adaptation with \(1{,}024\) real prompts on three domains and nearly matches it on the fourth.
\end{abstract}

\section{Introduction}

Speculative decoding accelerates large language model (LLM) inference by
letting a lightweight drafter propose tokens that a larger target verifies
in parallel, while preserving the target's output
distribution~\citep{leviathan2023fast,chen2023speculative}.
Parallel drafters such as DFlash achieve over \(6\times\)
lossless acceleration~\citep{chen2026dflash}, but their
speedup depends on how well they predict the target on
deployment queries. Drafter adaptation has been studied
using observed user queries~\citep{liu2024online} and,
more recently, on-policy and verification-derived
supervision~\citep{qian2026adaflash,lei2026draftopd}.

Existing drafter adaptation methods typically rely on historical
in-domain data or a continuing stream of deployment
queries~\citep{hong2025domain,liu2024online}.
However, when a drafter is first deployed to a new workload,
only a handful of representative queries may be available.
We study this \emph{seed-sparse} setting, where the target is
fixed and only \(16\) real in-domain prompts are provided,
without access to additional deployment traffic.
We refer to these real prompts as \emph{seeds}, distinct
from random seeds controlling training stochasticity.
At first glance, this scarcity may not be restrictive under
on-policy distillation (OPD), which can explore diverse
training states even from a small prompt set.
Indeed, recent work on autoregressive students shows that
a single query covers \(71.5\%\) of the states visited by
full-data OPD, while \(16\) diverse queries match full-data
training~\citep{fu2026rethinking}.

\begin{figure*}[t]
\centering
\includegraphics[width=\textwidth]{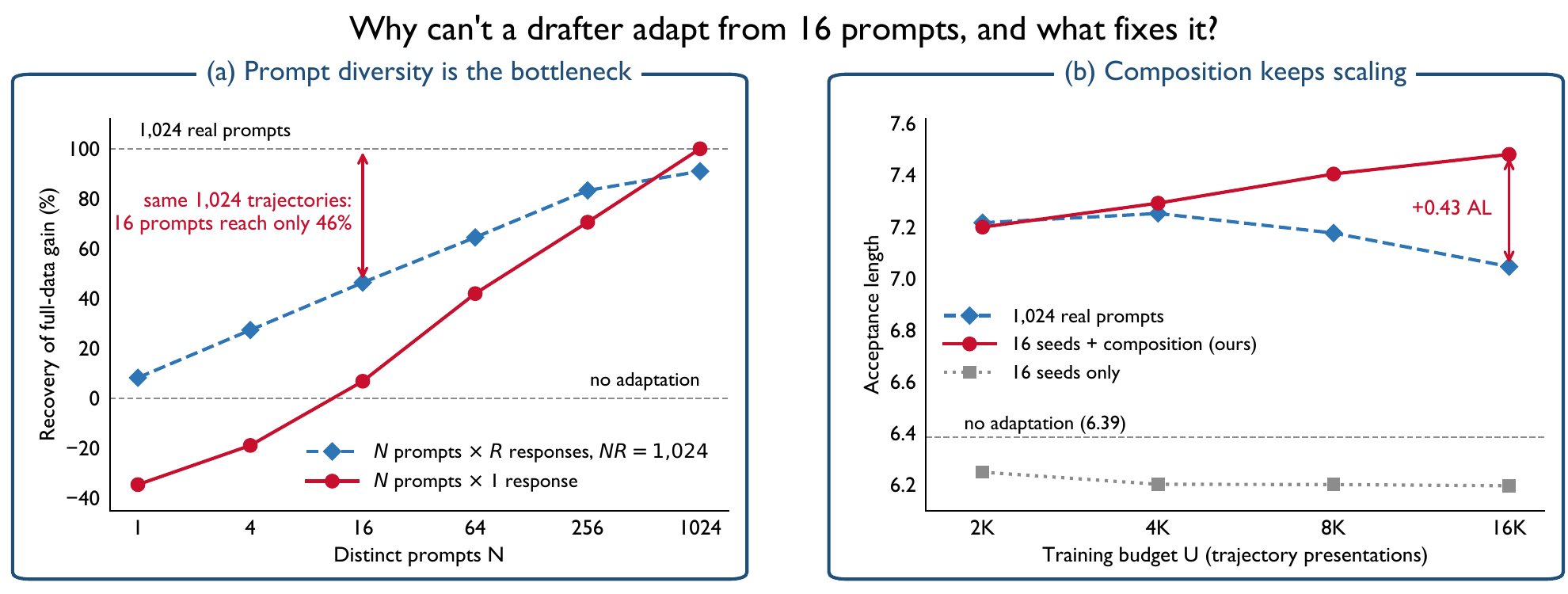}
\caption{\textbf{Few-seed drafter adaptation on GSM8K.}
(a) With a fixed budget of \(1{,}024\) trajectories, recovery improves with prompt diversity; \(16\) prompts with \(64\) responses each recover only \(46\%\) of the gain from \(1{,}024\) real prompts. The \(N\times R\) curve uses responses sampled at \(T=0.7\), while \(N\times1\) uses greedy responses.
(b) Composed prompts from \(16\) seeds continue improving with budget, while reusing \(1{,}024\) real prompts saturates and degrades.}
\label{fig:motivation}
\end{figure*}

We find that the prompt efficiency reported for autoregressive
OPD does not directly transfer to speculative drafter adaptation.
Adapting DFlash from only \(16\) real prompts can even degrade
the released drafter. Sampling more target responses helps but
remains insufficient: on GSM8K, \(16\) prompts with \(64\)
responses each recover only \(46\%\) of the gain from
\(1{,}024\) distinct real prompts under the same
\(1{,}024\)-trajectory budget (Figure~\ref{fig:motivation}a).
A key difference lies in how training states are generated.
In autoregressive OPD, the student samples its own responses,
creating different response prefixes and thus different
training states even for the same prompt. In speculative
drafting, lossless verification instead makes the committed
continuation follow the target: it is fixed under greedy
decoding and follows the target distribution under sampling.
Draft proposals and verification errors can still provide
drafter-dependent supervision~\citep{lei2026draftopd}.
However, additional responses to the same prompt need not
provide substantially different learning signals. Indeed,
we find that their gradients have \(3\)--\(21\) times higher
mean cosine similarity than gradients from different prompts.
A hierarchical gradient model captures this redundancy and,
with empirical calibration, predicts the relative
effectiveness of prompt--response allocations.

These findings motivate expanding prompts rather than repeatedly
resampling responses. Across four domains, several prompt-generation
methods, including seed-free generation, Self-Instruct,
Evol-Instruct, and Magpie, substantially outperform response
resampling, showing that the benefit is not specific to one
generator. We introduce simple target-driven pairwise composition: the frozen target combines pairs of real
seeds into new in-domain prompts and generates their responses,
without changing the drafter objective or serving procedure.
With only \(16\) real seeds, composition matches or exceeds
adaptation with \(1{,}024\) real prompts on three domains and
nearly matches it on the fourth. It also continues improving with training budget
(Figure~\ref{fig:motivation}b), and its gains
extend across seed selections, training objectives,
targets, and an autoregressive EAGLE-3 drafter~\citep{li2025eagle3}.
Our contributions are threefold:
\begin{itemize}
    \item \textbf{A prompt-efficiency gap.}
    We show that the extreme prompt efficiency of autoregressive
    OPD does not directly transfer to speculative drafter
    adaptation: response resampling cannot replace broader
    prompt support, even with verification-derived supervision.

    \item \textbf{A gradient-based explanation.}
    We identify substantial within-prompt gradient redundancy
    and develop a hierarchical model that predicts the relative
    effectiveness of held-out prompt--response allocations.

    \item \textbf{Prompt expansion for few-seed adaptation.}
    We show that multiple existing prompt-generation methods
    improve few-seed drafter adaptation, establishing prompt
    expansion as a general strategy rather than a
    generator-specific effect. We further introduce
    target-driven pairwise composition, which uses only
    \(16\) real seeds to match or exceed adaptation with
    \(1{,}024\) real prompts on three domains and nearly
    match it on the fourth.
\end{itemize}

\section{Related Work}
\paragraph{Speculative decoding.}
A lightweight drafter proposes tokens that the target verifies in parallel,
preserving the target distribution~\citep{leviathan2023fast,chen2023speculative}.
Drafters range from multi-token heads~\citep{cai2024medusa} and
feature-conditioned autoregressive models~\citep{li2024eagle,li2025eagle3}
to parallel block drafters: DFlash generates a whole block with a block-diffusion
model~\citep{chen2026dflash}, and DSpark adds a light sequential module to
recover intra-block dependencies~\citep{cheng2026dspark}. We study the data needed to specialize speculative
drafters to new workloads.

\paragraph{Adapting the drafter.}
Drafters are aligned to the target by distillation~\citep{goel2024direct} and
specialized with historical, curated or synthetic in-domain data~\citep{hong2025domain};
online methods update them from live traffic~\citep{liu2024online}, including
across heterogeneous targets~\citep{ramakrishnan2025omnidraft}. Other work
adapts the decoding policy~\citep{huang2025specdec,zhang2026learning} or keeps
drafters current as the target evolves~\citep{chen2026respec}. Closest to us,
AdaFlash adapts diffusion drafters with on-policy target
supervision~\citep{qian2026adaflash}, and Draft-OPD learns from draft-induced
states exposed by verification~\citep{lei2026draftopd}. These methods primarily study adaptation with in-domain
datasets or continuing query streams; we instead start
from only a few real prompts.

\paragraph{On-policy distillation and prompt synthesis.}
On-policy distillation (OPD) trains students on their own
states~\citep{gu2024minillm,agarwal2024onpolicy}, with further work on data
reuse~\citep{ko2024distillm} and the roles of teachers and
prompts~\citep{li2026rethinkingopd}. For autoregressive students, OPD works with a handful of queries~\citep{fu2026rethinking} or sparse token-level
supervision~\citep{sheng2026tokens}; we ask whether this prompt efficiency
transfers to drafters, whose committed trajectories are target-controlled.
For prompt expansion, Self-Instruct bootstraps from seed
examples~\citep{wang2023selfinstruct}, Evol-Instruct evolves existing
instructions~\citep{xu2024wizardlm}, and Magpie requires no
seeds~\citep{xu2025magpie}. We instead synthesize prompts for drafter
adaptation rather than instruction tuning.

\section{Why Few Seeds Are Not Enough}
\label{sec:diagnosis}

\paragraph{Setting.}
We adapt a released drafter \(q_{\theta_0}\) to a new domain for a frozen target, given only \(K\le16\) real prompts and no user traffic. Each training trajectory consists of a prompt and a target response, and we compare data sources at the same number of trajectory presentations \(U\). We report the gain in mean acceptance length on held-out prompts, \(\Delta\tau\), and its recovery relative to \(1{,}024\) real prompts at the same \(U\) (Appendices~\ref{app:notation} and~\ref{app:replay}). We study GSM8K, CodeAlpaca, and MedQA.

\subsection{Few Prompts Leave a Large Gap}
\label{sec:gap}

With one target response per prompt, recovery increases
steadily with the number of distinct prompts \(N\)
(Figure~\ref{fig:motivation}a). At \(N=256\), recovery
reaches \(48\%\)--\(75\%\), but at \(N=16\), even the
best checkpoint recovers only \(5\%\)--\(27\%\).
Longer training does not close this gap: on GSM8K,
training with \(16\) seeds to \(U=4{,}096\) ends below
the released drafter (\(-21\%\)).
Unlike autoregressive OPD, where student rollouts
can explore new prefixes even from a fixed query
\citep{fu2026rethinking}, speculative drafting
commits to target-controlled continuations.
Under greedy decoding, these are fully determined
by the prompt; under sampling, they still follow
the target distribution (Proposition~\ref{prop:states}).

\subsection{Response Diversity Cannot Replace Prompt Diversity}
\label{sec:responses}

One remedy is to sample more responses per seed.
We fix the budget at \(1{,}024\) trajectories and
vary their allocation across \(N\) prompts
(Figure~\ref{fig:motivation}a).
We sample responses at \(T=0.7\), since
greedy decoding is deterministic.
A single prompt with \(1{,}024\) responses recovers
at most \(17\%\) of the gain from \(1{,}024\)
real prompts, while \(16\) prompts with \(64\)
responses each recover \(23\%\)--\(56\%\).
Quadrupling the responses for \(16\) prompts adds
only \(9\)--\(11\) recovery points.
On GSM8K, using \(64\) distinct prompts instead
adds \(18\) points under the same budget.
This limitation holds for Draft-OPD, which
exploits draft-induced signals from verification errors.
On GSM8K, adapting from \(16\) seeds yields only
\(+0.018\) acceptance length, versus \(+0.536\)
with prompt composition (Section~\ref{sec:objectives}).
Response resampling reduces trajectory-level noise
but does not remove prompt-specific variation.

\begin{table}[t]
\centering
\small
\setlength{\tabcolsep}{6pt}
\begin{tabular}{lcccc}
\toprule
Domain & $\rho_w$ & $\rho_b$ & $f_\infty(16)$ & $16{\times}64$ \\
\midrule
CodeAlpaca & 0.46 & 0.022 & 0.45 & 23\% \\
GSM8K      & 0.42 & 0.041 & 0.63 & 46\% \\
MedQA      & 0.32 & 0.109 & 0.89 & 56\% \\
\bottomrule
\end{tabular}
\caption{Within-prompt ($\rho_w$) and between-prompt
($\rho_b$) mean cosine similarities of drafter-loss
gradients at $\theta_0$.
$f_\infty(16)$ (Eq.~\eqref{eq:shared_fraction_limit})
is the model-implied fraction of shared gradient energy
as responses per prompt increase.
The last column reports measured recovery for
16 prompts with 64 responses each (best checkpoint
up to $U=1{,}024$, averaged over three runs).}
\label{tab:rho}
\end{table}

\subsection{Responses to One Prompt Are Redundant}
\label{sec:redundancy}

We compute per-trajectory gradients of the drafter loss
at $\theta_0$, using target responses sampled at $T=0.7$.
Let $\rho_w$ and $\rho_b$ denote the mean gradient cosine
similarities within and across prompts, respectively.
Table~\ref{tab:rho} shows that $\rho_w$ is roughly $3$--$21$
times larger than $\rho_b$, indicating that responses
to the same prompt provide more redundant training signals. 

\paragraph{Modeling gradient redundancy.}
We decompose each trajectory gradient into domain-shared,
prompt-specific, and trajectory-specific components.
Sampling more responses reduces trajectory-level noise
but leaves the prompt-specific component unchanged.
Under this model, the shared fraction of aggregate
gradient energy approaches
\begin{equation}
f_\infty(N)
=
\frac{N\rho_b}{\rho_w+(N-1)\rho_b},
\label{eq:shared_fraction_limit}
\end{equation}
as responses per prompt increase.
This characterizes gradient sharing, not an upper bound
on adaptation performance (Appendix~\ref{app:rho}). 

\paragraph{Empirical validation.}
A monotone mapping calibrated on single-response
configurations predicts recovery rankings for held-out
multi-response allocations (Spearman $\rho=0.92$ on
GSM8K and $\rho=1.00$ on MedQA), consistent with
diminishing returns from response resampling
(Appendix~\ref{app:rho}).

These findings motivate expanding prompt support
rather than repeatedly sampling responses from
the same seeds.


\section{Pairwise Prompt Composition}
\label{sec:method}

Section~\ref{sec:diagnosis} motivates expanding prompt
diversity while preserving domain-relevant training signals.
Single-seed rewriting tends to remain close to its source,
while seed-free generation can drift from the target domain
(Section~\ref{sec:why}). We therefore use the frozen target
to compose pairs of real seeds into new prompts, combining
multiple in-domain examples to encourage diversity while
preserving domain relevance.

\paragraph{Composition.}
Given seeds \(\mathcal{S}=\{x_1,\ldots,x_K\}\), each request
uniformly samples an unordered pair from the \(\binom{K}{2}\)
possible pairs. The frozen target generates a new prompt
\(\tilde{x}\sim\mathcal{C}_T(\cdot\mid x_i,x_j)\)
that combines the skills or concepts of both seeds while
preserving the domain and task format, rather than
paraphrasing either input.
As in our other seed-based generators, each request also
includes one or two variation directives sampled from a
fixed domain-specific list. The instructions and generation
parameters are provided in Appendix~\ref{app:prompts}.

\paragraph{Rollout and adaptation.}
After validity and deduplication checks, the target answers
each retained prompt by greedy decoding,
\(\tilde{y}=y^\ast(\tilde{x})\), matching the trajectory
committed by greedy serving (Proposition~\ref{prop:states}).
The resulting set
\(\widetilde{\mathcal{D}}=\{(\tilde{x}_b,\tilde{y}_b)\}_{b=1}^{B}\)
is used to adapt the drafter from \(\theta_0\) for \(U\)
trajectory presentations with its original training objective.
By default, \(B=U=4{,}096\): we issue \(6{,}144\) requests
and retain the first \(4{,}096\) valid trajectories.
Construction takes about \(15\) minutes on one H800 GPU,
including target responses. The target remains frozen,
and the drafter architecture, training objective, and
verification rule remain unchanged. Thus, serving remains
lossless, and the generated data are compatible with
other drafter objectives (Section~\ref{sec:objectives}).

\begin{table*}[t]
\centering
\small
\setlength{\tabcolsep}{5pt}
\resizebox{\textwidth}{!}{%
\begin{tabular}{llcccccccc}
\toprule
& &
\multicolumn{2}{c}{GSM8K} &
\multicolumn{2}{c}{CodeAlpaca} &
\multicolumn{2}{c}{ShareGPT} &
\multicolumn{2}{c}{MedQA} \\
\cmidrule(lr){3-4}
\cmidrule(lr){5-6}
\cmidrule(lr){7-8}
\cmidrule(lr){9-10}
& Training data
& $\Delta\tau$ & Speedup
& $\Delta\tau$ & Speedup
& $\Delta\tau$ & Speedup
& $\Delta\tau$ & Speedup \\
\midrule
& Released drafter ($\tau_0$)
& 6.39 & 4.01$\times$
& 6.27 & 3.47$\times$
& 3.64 & 2.23$\times$
& 3.62 & 2.42$\times$ \\

\midrule
\multirow{2}{*}{\shortstack[l]{Fixed prompt\\support}}
& 16 seeds
& $-0.185$ & 3.92$\times$
& $-0.893$ & 3.07$\times$
& $-0.271$ & 2.07$\times$
& $-0.268$ & 2.26$\times$ \\

& 16 seeds $\times$ 64 responses
& $+0.313$ & 4.19$\times$
& $-0.021$ & 3.47$\times$
& $+0.035$ & 2.26$\times$
& $+0.115$ & 2.51$\times$ \\

\midrule
\multirow{5}{*}{\shortstack[l]{Expanded prompt\\support}}
& Seed-free generation
& $+0.689$ & 4.42$\times$
& $+0.176$ & 3.58$\times$
& $+0.143$ & 2.31$\times$
& $+0.275$ & 2.62$\times$ \\

& Magpie
& $+0.585$ & 4.34$\times$
& $+0.178$ & 3.58$\times$
& $\mathbf{+0.163}$ & $\mathbf{2.32\times}$
& $+0.291$ & 2.63$\times$ \\

& Self-Instruct
& $+0.664$ & 4.40$\times$
& $+0.225$ & 3.59$\times$
& $+0.145$ & 2.31$\times$
& $+0.301$ & 2.65$\times$ \\

& Evol-Instruct
& $+0.767$ & 4.44$\times$
& $+0.191$ & 3.59$\times$
& $+0.134$ & 2.31$\times$
& $+0.276$ & 2.62$\times$ \\

& Pairwise composition (ours)
& $\mathbf{+0.893}$ & $\mathbf{4.54\times}$
& $\mathbf{+0.261}$ & $\mathbf{3.62\times}$
& $+0.155$ & $\mathbf{2.32\times}$
& $\mathbf{+0.325}$ & $\mathbf{2.66\times}$ \\

\midrule
\multicolumn{2}{l}{1,024 real prompts (reference)}
& $+0.889$ & 4.51$\times$
& $+0.186$ & 3.56$\times$
& $+0.135$ & 2.31$\times$
& $+0.328$ & 2.67$\times$ \\

\midrule
\multicolumn{2}{l}{Pairwise composition (ours, $U=16{,}384$)}
& $+1.096$ & 4.65$\times$
& $+0.288$ & 3.67$\times$
& $+0.162$ & 2.33$\times$
& $+0.410$ & 2.72$\times$ \\

\bottomrule
\end{tabular}%
}
\caption{
\textbf{Prompt expansion improves few-seed drafter adaptation.}
The first row reports the released drafter's acceptance length
$\tau_0$; adaptation rows report gains $\Delta\tau$ over $\tau_0$.
All methods use $U=4{,}096$ trajectory presentations unless
otherwise indicated.
Bold marks the best non-reference result at $U=4{,}096$
in each column.
}
\label{tab:main}
\end{table*}

\section{Experiments}
\label{sec:experiments}

\subsection{Experimental Setup}
\label{sec:setup}

\paragraph{Models and domains.}
We use Qwen3-8B as the frozen target~\citep{qwen3} and the released
Qwen3-8B-DFlash-b16 drafter (block size \(16\))~\citep{chen2026dflash}.
We evaluate four domains: GSM8K for grade-school
mathematics~\citep{cobbe2021gsm8k}, CodeAlpaca for code
instructions~\citep{codealpaca}, ShareGPT for open-ended
dialogue~\citep{vicuna2023}, and MedQA for medical exam
questions~\citep{jin2021medqa}.
For each domain, we hold out \(256\) prompts and evaluate on
those whose greedy target responses terminate within the
generation limit (\(220\)--\(256\) per domain).
From the remaining pool, we sample \(K=16\) real seed prompts
and \(1{,}024\) real prompts for reference adaptation.

\paragraph{Training and budget.}
Unless stated otherwise, all methods adapt the same released
drafter using the D-PACE objective of DFlash, a learning rate
of \(1.5\times10^{-4}\), and two gradient-accumulation steps.
We fix the training budget at \(U=4{,}096\) trajectory
presentations, repeating smaller adaptation sets as needed.
This budget matches trajectory presentations rather than
training tokens. Table~\ref{tab:tokens} provides a
token-budget comparison, showing that token volume
alone does not explain the performance differences. Appendix~\ref{app:budget} reports adaptation-set
sizes and response lengths.
Results are averaged over two independent training runs
at the final checkpoint.

\paragraph{Metrics.}
We report mean acceptance length \(\tau\) and its gain
over the released drafter, \(\Delta\tau\), measured by
trajectory replay (Appendix~\ref{app:replay}).
Recovery is defined as the ratio of a method's
\(\Delta\tau\) to that of \textsc{Real-1024} at the
same budget \(U\).
Wall-clock speedup over target-only decoding is measured
with SGLang~\citep{zheng2024sglang} on one H800 GPU at batch size \(1\) and
temperature \(0\). 

\paragraph{Compared data.}
We compare fixed and expanded prompt support.
For fixed support, \textsc{Seeds} uses one greedy target
response for each of the \(16\) seeds.
\textsc{Responses} samples \(64\) target responses per
seed at \(T=0.7\), yielding \(1{,}024\) trajectories.

For expanded support, each method generates \(4{,}096\)
new prompts. \textsc{Seed-free} generates prompts from
a domain description without seeds.
Self-Instruct bootstraps instructions from seed
examples~\citep{wang2023selfinstruct}, Evol-Instruct
evolves seed instructions~\citep{xu2024wizardlm},
and Magpie elicits user queries from the aligned target
without seeds~\citep{xu2025magpie}.
Our method composes pairs of real seeds
(Section~\ref{sec:method}).
Our controlled generators share the same domain-specific
variation directives, while the external baselines use
their own generation instructions.
All generated prompts undergo the same validity and
deduplication checks and are answered greedily by the
frozen target.
\textsc{Real-1024} uses \(1{,}024\) real in-domain prompts
and serves as the reference.

\subsection{Expanding Prompt Support Improves Adaptation}
\label{sec:main}

Table~\ref{tab:main} shows that expanding prompt support
is substantially more effective than repeatedly sampling
responses from a fixed prompt set.
Training on only \(16\) seeds reduces acceptance length
below the released drafter in all four domains.
Sampling \(64\) responses per seed improves adaptation
but remains well below the real-prompt reference:
the gains are \(+0.313\) on GSM8K, \(-0.021\) on
CodeAlpaca, \(+0.035\) on ShareGPT, and \(+0.115\)
on MedQA.
In contrast, generating new prompts consistently
improves adaptation across all four domains.
This holds for seed-free generation, Magpie,
Self-Instruct, Evol-Instruct, and pairwise composition.
The benefit is therefore not specific to one generator,
supporting the finding of Section~\ref{sec:diagnosis}
that limited prompt support is a central bottleneck
in few-seed adaptation.

Among these methods, pairwise composition achieves the largest
acceptance-length gains on GSM8K, CodeAlpaca, and MedQA, while
remaining competitive with Magpie on ShareGPT. Compared with
the strongest synthetic baseline in each domain, composition
achieves improvements on GSM8K over Evol-Instruct
(+0.126, 95\% CI [+0.075, +0.180]) and on MedQA over
Self-Instruct (+0.024, 95\% CI [+0.011, +0.037]).
Both paired evaluation-prompt confidence intervals exclude zero.
With only \(16\) real seeds, composition also achieves
performance comparable to or better than adaptation
with \(1{,}024\) real prompts at \(U=4{,}096\)
across all four domains: paired evaluation-prompt
confidence intervals include zero on GSM8K and MedQA
and lie above zero on CodeAlpaca and ShareGPT
(Appendix~\ref{app:ci}, Table~\ref{tab:ci}, left).
These gains translate into comparable wall-clock speedups
across all four domains. Importantly, composition can generate
additional prompts as the training budget grows, enabling
further improvements beyond the fixed real-prompt reference,
as examined next.

\paragraph{Robustness checks.}
We repeat the seed-only and composition adaptations
using four different sets of \(16\) real prompts on
GSM8K and MedQA. Across all eight seed sets,
seed-only adaptation degrades the released drafter,
whereas composition recovers \(93\%\)--\(105\%\)
of the gain from \(1{,}024\) real prompts.
Mean recovery is \(97\%\) on GSM8K and \(101\%\)
on MedQA (Appendix~\ref{app:seedset}).
These results complement the paired evaluation-prompt
confidence intervals reported above
(Appendix~\ref{app:ci}).
Moreover, at matched response-token budgets,
composition retains \(86\%\)--\(105\%\) of the
real-prompt gain across all four domains
(Table~\ref{tab:tokens}).
Together, these checks support the robustness
of few-seed prompt expansion.

\subsection{Scaling with Expanded Prompt Support}
\label{sec:scaling}

We next examine whether prompt expansion continues
to benefit from larger training budgets.
Repeated training on the fixed \textsc{Real-1024}
set saturates and eventually degrades, reaching
\(+0.661\), \(-0.140\), and \(+0.229\) acceptance-length
gains on GSM8K, CodeAlpaca, and MedQA at
\(U=16{,}384\), respectively.
In contrast, composition continues improving over
the tested budget range, reaching \(+1.096\),
\(+0.288\), and \(+0.410\) on the same domains.
It also achieves \(+0.162\) on ShareGPT at the
extended budget (Table~\ref{tab:main}).
The improvements on GSM8K, CodeAlpaca, and MedQA
are accompanied by higher serving speedups than
continued training on \textsc{Real-1024} at the
same extended budget (Appendix~\ref{app:scaling}).

This scaling behavior is not unique to pairwise
composition. Single-seed rewriting and Self-Instruct
also continue improving when supplied with
\(16{,}384\) new prompts. Composition remains ahead
of both on GSM8K and performs comparably on
CodeAlpaca, where it generates about \(2.7\times\)
as many distinct prompts from the same number of
generation requests (Appendix~\ref{app:scaling}).
Together, these results show that expanding prompt
support can sustain adaptation gains as the training
budget increases, whereas repeatedly reusing a fixed
prompt set eventually yields diminishing returns.

\subsection{Generalization Across Targets and Domains}
\label{sec:generalization}

\begin{figure}[t]
\centering
\includegraphics[width=\columnwidth]{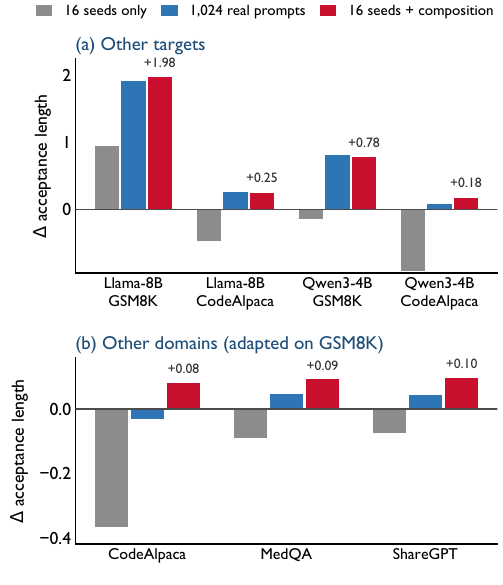}
\caption{Generalization. (a) Prompts built from 16 Qwen3-8B seeds are reused for other targets, with responses regenerated by each target ($U=4{,}096$). (b) Drafters adapted on GSM8K, evaluated on other domains. Bars show the change in acceptance length relative to each target's released drafter.}
\label{fig:generalization}
\end{figure}

Figure~\ref{fig:generalization} examines whether
composed prompts remain useful beyond the target
and domain used to generate them.
First, we reuse prompts originally composed by Qwen3-8B
from \(16\) real seeds with two other targets,
Llama-3.1-8B and Qwen3-4B, regenerating only the
responses with each target. Composition improves both
released drafters on GSM8K and CodeAlpaca and comes
within \(0.04\) acceptance-length points of, or
exceeds, adaptation with \(1{,}024\) real prompts
in all four settings (Figure~\ref{fig:generalization}a).
These results suggest that the generated prompts
remain useful across target models.

Second, we adapt the drafter on GSM8K and evaluate
it on CodeAlpaca, MedQA, and ShareGPT
(Figure~\ref{fig:generalization}b).
While training on the original \(16\) seeds degrades
cross-domain acceptance length, composition yields
positive gains of \(+0.08\), \(+0.09\), and \(+0.10\),
respectively, comparable to or greater than adaptation
on \(1{,}024\) real GSM8K prompts.
Together, these results suggest that composition
improves target-domain adaptation without sacrificing
cross-domain performance.

\begin{table}[t]
\centering
\small
\setlength{\tabcolsep}{4pt}
\begin{tabular}{lcccc}
\toprule
& \multicolumn{2}{c}{GSM8K}
& \multicolumn{2}{c}{CodeAlpaca} \\
\cmidrule(lr){2-3}
\cmidrule(lr){4-5}
Training data & $\tau$ & Speedup & $\tau$ & Speedup \\
\midrule
Released EAGLE-3
& 2.43 & 1.60$\times$
& 2.33 & 1.52$\times$ \\
16 seeds
& 2.60 & 1.67$\times$
& 2.31 & 1.47$\times$ \\
Pairwise composition
& 4.38 & 2.76$\times$
& 3.74 & 2.28$\times$ \\
1,024 real prompts
& 4.41 & 2.75$\times$
& 3.84 & 2.28$\times$ \\
\bottomrule
\end{tabular}
\caption{
\textbf{Prompt expansion also benefits EAGLE-3.}
Mean acceptance length $\tau$ and measured serving
speedup for an autoregressive drafter on GSM8K
and CodeAlpaca. Adaptation uses $U=4{,}096$
trajectory presentations, averaged over two runs.
}
\label{tab:eagle3}
\end{table}

\paragraph{Across drafter architectures.}
We further evaluate EAGLE-3~\citep{li2025eagle3}, an autoregressive
speculative drafter, on GSM8K and CodeAlpaca.
We adapt its released head using the same training
data as DFlash, with \(U=4{,}096\) trajectory
presentations and two independent training runs.
We use the SpecForge~\citep{SpecForge} trainer with learning rate
\(5\times10^{-5}\), batch size \(1\), and the
released head's fixed draft vocabulary.
Acceptance length and speedup are measured with
SGLang chain drafting (seven steps, top-\(1\)).
Composition recovers \(99\%\) and \(93\%\) of the
gain from \(1{,}024\) real prompts, respectively,
whereas training on the \(16\) seeds yields
little improvement (Table~\ref{tab:eagle3}).
Thus, the benefit of prompt expansion extends
beyond diffusion-based drafters.

\begin{figure}[t]
\centering
\includegraphics[width=\columnwidth]{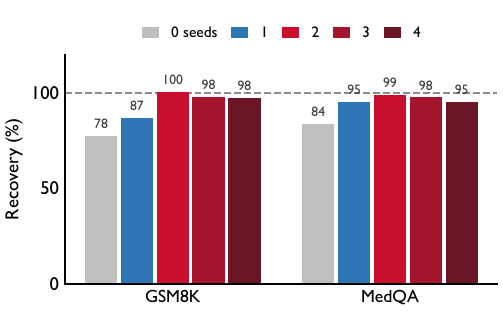}
\caption{\textbf{Effect of seed conditioning.}
Recovery improves from zero to two conditioning seeds, while providing
additional seeds brings no further gain.}
\label{fig:seed-conditioning}
\end{figure}

\section{Analysis}
\label{sec:analysis}

\subsection{What Makes New Prompts Useful?}
\label{sec:why}

Section~\ref{sec:redundancy} suggests that useful prompt
expansion should introduce diverse prompt-conditioned gradient
directions while preserving domain-relevant training signals.
We examine these properties across synthetic generators with
different levels of seed conditioning.

\paragraph{Diversity and domain alignment.}
On GSM8K, we construct \(1{,}024\)-prompt sets from two
disjoint four-seed sets, with two independent generations
per set, using single-seed rewriting, seed-free generation,
and pairwise composition. Real prompts serve as a reference.
We measure diversity by the fraction of prompts with a
near duplicate within the same set (character \(8\)-gram
Jaccard similarity at least \(0.6\)), and domain alignment
by the mean gradient cosine similarity to held-out real
prompts (\(0.187\) for real prompts).
Single-seed rewriting preserves domain alignment
(\(0.16\)--\(0.20\)) but produces many near-duplicates
(\(43\%\)--\(51\%\)). Seed-free generation is also
repetitive (\(42\%\)) and has the lowest alignment
(\(0.125\)). Pairwise composition maintains comparable
alignment (\(0.17\)--\(0.20\)) while reducing near-duplicates
to \(10\%\)--\(25\%\). Its recovery (\(65\%\)--\(75\%\))
exceeds that of single-seed rewriting (\(58\%\)--\(59\%\))
and matches or exceeds seed-free generation (\(66\%\)).
These results suggest that useful prompt expansion
increases diversity without sacrificing domain alignment.

\paragraph{Not an easier-data effect.}
Because the target generates synthetic prompts, they might
simply be easier for the initial drafter. However, at
\(\theta_0\), drafter loss and acceptance length on real
prompts fall within the range spanned by the synthetic
sets. The gains therefore cannot be explained simply
by generating easier adaptation examples.

\paragraph{Not a token-count effect.}
Our default budget matches trajectory presentations, and composed responses
are longer than real ones. At equal response tokens, composition still
recovers \(86\%\)--\(105\%\) of the real-prompt gain
(Table~\ref{tab:tokens}). This suggests that the benefit is not
simply due to greater token exposure. Indeed, composition continues
to improve when supplied with new prompts, whereas additional
training on the fixed \textsc{Real-1024} set yields diminishing or
negative returns, with the gain on CodeAlpaca dropping from
\(+0.186\) to \(+0.025\) when the training budget is doubled.

\begin{table}[t]
\centering
\small
\setlength{\tabcolsep}{2.5pt}
\resizebox{\columnwidth}{!}{%
\begin{tabular}{lcccc}
\toprule
& GSM8K & CodeAlpaca & ShareGPT & MedQA \\
\midrule
Response-token budget (M)
    & 1.05 & 1.34 & 3.13 & 2.66 \\
\midrule
Pairwise composition
    & \(+0.862\) & \(+0.160\) & \(+0.142\) & \(+0.320\) \\
\textsc{Real-1024}
    & \(+0.889\) & \(+0.186\) & \(+0.135\) & \(+0.328\) \\
\bottomrule
\end{tabular}%
}
\caption{\textbf{Gains at equal response-token budgets.}
We report \(\Delta\tau\) over the released drafter, averaged
over two training runs. Composition uses the first generated
trajectories, each presented once, until matching the response-token
exposure of \textsc{Real-1024} at \(U=4{,}096\).}
\label{tab:tokens}
\end{table}

\subsection{How Many Seeds per Request?}
\label{sec:seed-conditioning}

Figure~\ref{fig:seed-conditioning} varies the number of
conditioning seeds from zero to four. All settings share
the same instruction template, variation directives,
sampling parameters, filtering rules, and budgets,
differing only in the number of seeds provided.
Zero seeds corresponds to domain-only generation,
one to single-seed rewriting, and two to pairwise
composition.
Conditioning on real seeds consistently helps.
On GSM8K, recovery rises from \(78\%\) without seeds
to \(87\%\) with one and \(100\%\) with two.
On MedQA, it increases from \(84\%\) to \(95\%\)
and \(99\%\), respectively. Additional seeds bring
no further improvement: three- and four-seed
conditioning reach \(98\%\) on GSM8K and \(98\%\)
and \(95\%\) on MedQA. Pairwise composition thus
captures the benefit of seed conditioning without
requiring higher-order combinations.

\subsection{Uniform Pairs Suffice}
\label{sec:simple}

We examine mixing and selection heuristics.

\paragraph{Mixing with seed-free generation.}
At \(K=4\) and \(U=1{,}024\), replacing \(25\%\)
of composed prompts with seed-free generations improves
recovery by up to \(7\) points on two domains but
provides no gain on the third. This advantage disappears
at larger scale: on GSM8K at \(U=8{,}192\), pure
composition reaches \(+1.04\) acceptance length,
compared with \(+1.01\) for the mixture and \(+1.02\)
when the domain description is treated as an additional
seed. We therefore omit a separate mixing coefficient.

\paragraph{Selection from a larger pool.}
We generate approximately \(12{,}000\) composed candidates
and select \(4{,}096\) using six alignment- and
coverage-based heuristics in feature and gradient spaces.
Each selection is compared with two independent random
subsets of the same pool (Figure~\ref{fig:selection}).

Random subsets already achieve \(101\%\) recovery
on GSM8K and \(104\%\)--\(128\%\) on CodeAlpaca.
Alignment-based selection underperforms random sampling
on GSM8K but shows no reliable advantage on CodeAlpaca.
Coverage-based methods yield modest, inconsistent gains:
feature-space facility location improves recovery by
\(4.0\) points on GSM8K and \(12.8\) on CodeAlpaca,
but neither improvement is statistically reliable.
No selection rule significantly outperforms random
sampling; align + decorrelate (feat.) performs
significantly worse on GSM8K.
Thus, additional selection provides no consistent
benefit, and our default method uses uniform pair
sampling without a selector.

\subsection{Composition Complements the Training Objective}
\label{sec:objectives}

\begin{figure}[t]
\centering
\includegraphics[width=\columnwidth]{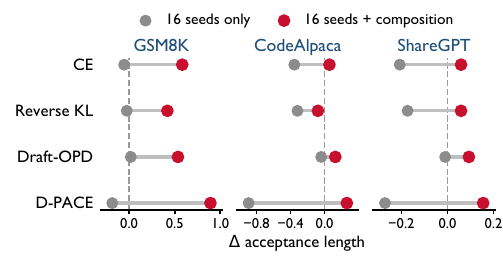}
\caption{\textbf{Composition complements drafter objectives.}
Replacing the \(16\) real seeds with composed experience improves
acceptance length for all \(12/12\) objective--domain pairs at the
same training budget.}
\label{fig:objectives}
\end{figure}

Pairwise composition changes the adaptation data rather
than the training objective. We therefore test whether
its benefits extend beyond D-PACE using four drafter
objectives on GSM8K, CodeAlpaca, and ShareGPT
(Figure~\ref{fig:objectives}).
For each objective, we compare adaptation from the
original \(16\) seeds with \(4{,}096\) composed
trajectories under the same training budget
\(U=4{,}096\).
Seed-only adaptation is consistently weak and often
harmful. Composition improves acceptance length
for all \(12\) objective--domain combinations,
with gains ranging from \(+0.103\) to \(+1.154\).
D-PACE shows the largest improvements:
\(+1.078\), \(+1.154\), and \(+0.426\) on
GSM8K, CodeAlpaca, and ShareGPT, respectively.
Even Draft-OPD, which exploits draft-induced signals
from verification errors, gains an additional
\(+0.103\)--\(+0.518\) from composition.
These results show that expanding prompt support
complements improvements to the drafter objective:
verification-derived supervision can improve learning
from fixed prompts, while composition provides
additional prompt-conditioned experience.

\section{Conclusion}
\label{sec:conclusion}

We investigate prompt scarcity in speculative drafter adaptation
and find that the prompt efficiency observed in autoregressive
on-policy distillation does not directly transfer to speculative
drafters. Resampling target responses from a small prompt set
yields diminishing returns, while increasing prompt diversity
improves adaptation. Gradient analysis reveals greater
redundancy among responses to the same prompt than across
different prompts, and a hierarchical model captures the
effects of this redundancy on prompt--response allocations.
To address limited prompt support, we evaluate several
synthetic prompt-generation strategies and introduce
target-driven pairwise composition, which combines scarce
real seeds into new in-domain adaptation examples.
Across four domains, composition using only \(16\) real seeds
achieves performance comparable to adaptation with
\(1{,}024\) real prompts, without modifying the drafter
objective or serving procedure. These results identify
prompt scarcity as a bottleneck in cold-start drafter
adaptation and establish prompt expansion as an effective
remedy.

\section*{Limitations}

Our study has several limitations. First, most
experiments use DFlash with Qwen3-8B as the target.
Although we additionally evaluate EAGLE-3, other
targets, and training objectives, broader validation
across drafter architectures, model scales, and
decoding settings remains necessary.
Second, our experiments focus on offline adaptation
to four domains. While we test multiple seed sets
on GSM8K and MedQA, real deployment workloads may
exhibit distribution shifts, evolving query patterns,
and varying seed quality beyond those examined here.
Third, our gradient analysis provides an empirical
explanation of prompt redundancy rather than a
theoretical guarantee of downstream adaptation
performance.
Finally, prompt composition requires additional
target-model inference to generate synthetic prompts
and responses. While this cost can be amortized
during offline adaptation, its practicality depends
on the available compute budget and deployment duration.


\bibliographystyle{plainnat}
\bibliography{custom}

@inproceedings{leviathan2023fast,
  title     = {Fast Inference from Transformers via Speculative Decoding},
  author    = {Leviathan, Yaniv and Kalman, Matan and Matias, Yossi},
  booktitle = {Proceedings of the 40th International Conference on Machine Learning},
  series    = {Proceedings of Machine Learning Research},
  volume    = {202},
  pages     = {19274--19286},
  year      = {2023},
  publisher = {PMLR}
}

@article{chen2023speculative,
  title   = {Accelerating Large Language Model Decoding with Speculative Sampling},
  author  = {Chen, Charlie and Borgeaud, Sebastian and Irving, Geoffrey
             and Lespiau, Jean-Baptiste and Sifre, Laurent and Jumper, John},
  journal = {arXiv preprint arXiv:2302.01318},
  year    = {2023}
}

@article{chen2026dflash,
  title={Dflash: Block diffusion for flash speculative decoding},
  author={Chen, Jian and Liang, Yesheng and Liu, Zhijian},
  journal={arXiv preprint arXiv:2602.06036},
  year={2026}
}

@inproceedings{liu2024online,
  title     = {Online Speculative Decoding},
  author    = {Liu, Xiaoxuan and Hu, Lanxiang and Bailis, Peter
             and Cheung, Alvin and Deng, Zhijie and Stoica, Ion
             and Zhang, Hao},
  booktitle = {Proceedings of the 41st International Conference on Machine Learning},
  series    = {Proceedings of Machine Learning Research},
  volume    = {235},
  pages     = {31131--31146},
  year      = {2024},
  publisher = {PMLR}
}

@article{qian2026adaflash,
  title={{AdaFlash}: Adaptive Speculative Decoding via On-Policy Distilled Diffusion Drafters},
  author={Qian, Yu-Yang and Wu, Hao-Cong and Chen, Chen and Sun, Jiacheng and Dong, Zhenhua and Zhao, Peng and Zhou, Zhi-Hua},
  journal={arXiv preprint arXiv:2607.19223},
  year={2026}
}

@article{lei2026draftopd,
  title   = {{Draft-OPD}: On-Policy Distillation for Speculative Draft Models},
  author  = {Lei, Haodi and Li, Yafu and Zhang, Haoran
             and Zhang, Shunkai and Cheng, Qianjia
             and Qu, Xiaoye and Cui, Ganqu and Zhou, Bowen
             and Ding, Ning and Luo, Yun and Cheng, Yu},
  journal = {arXiv preprint arXiv:2605.29343},
  year    = {2026}
}

@article{hong2025domain,
  title={Training domain draft models for speculative decoding: Best practices and insights},
  author={Hong, Fenglu and Raju, Ravi and Li, Jonathan Lingjie and Li, Bo and Thakker, Urmish and Ravichandran, Avinash and Jain, Swayambhoo and Hu, Changran},
  journal={arXiv preprint arXiv:2503.07807},
  year={2025}
}

@inproceedings{cai2024medusa,
  title     = {Medusa: Simple {LLM} Inference Acceleration Framework with Multiple Decoding Heads},
  author    = {Cai, Tianle and Li, Yuhong and Geng, Zhengyang and Peng, Hongwu and Lee, Jason D. and Chen, Deming and Dao, Tri},
  booktitle = {Proceedings of the 41st International Conference on Machine Learning},
  series    = {Proceedings of Machine Learning Research},
  volume    = {235},
  pages     = {5209--5235},
  year      = {2024},
  publisher = {PMLR}
}

@inproceedings{li2024eagle,
  title     = {{EAGLE}: Speculative Sampling Requires Rethinking Feature Uncertainty},
  author    = {Li, Yuhui and Wei, Fangyun and Zhang, Chao and Zhang, Hongyang},
  booktitle = {Proceedings of the 41st International Conference on Machine Learning},
  series    = {Proceedings of Machine Learning Research},
  volume    = {235},
  pages     = {28935--28948},
  year      = {2024},
  publisher = {PMLR}
}

@inproceedings{li2025eagle3,
  title     = {{EAGLE-3}: Scaling up Inference Acceleration of Large Language Models via Training-Time Test},
  author    = {Li, Yuhui and Wei, Fangyun and Zhang, Chao and Zhang, Hongyang},
  booktitle = {Advances in Neural Information Processing Systems},
  volume    = {38},
  year      = {2025}
}

@misc{cheng2026dspark,
  title         = {{DSpark}: Confidence-Scheduled Speculative Decoding with Semi-Autoregressive Generation},
  author        = {Cheng, Xin and Yu, Xingkai and Shao, Chenze and Li, Jiashi and
                   Xiong, Yunfan and Qian, Yi and Zhu, Jiaqi and Ma, Shirong and
                   Zhang, Xiaokang and Ye, Jiasheng and Chen, Qinyu and Deng, Chengqi and
                   Yu, Jiping and Dai, Damai and Zhang, Zhengyan and Wei, Yixuan and
                   Tan, Yixuan and Yang, Wenkai and Xu, Runxin and Wu, Yu and
                   Xu, Zhean and Wang, Xuanyu and Chen, Muyang and Tian, Rui and
                   Bi, Xiao and Hao, Zhewen and Chen, Shaoyuan and Cao, Huanqi and
                   Zhang, Wentao and Xu, Anyi and Zhang, Huishuai and Zhao, Dongyan and
                   Liang, Wenfeng},
  year          = {2026},
  eprint        = {2607.05147},
  archivePrefix = {arXiv},
  primaryClass  = {cs.AI}
}

@misc{goel2024direct,
  title         = {Direct Alignment of Draft Model for Speculative Decoding with Chat-Fine-Tuned LLMs},
  author        = {Goel, Raghavv and Gagrani, Mukul and Jeon, Wonseok and
                   Park, Junyoung and Lee, Mingu and Lott, Christopher},
  year          = {2024},
  eprint        = {2403.00858},
  archivePrefix = {arXiv},
  primaryClass  = {cs.LG}
}

@inproceedings{ramakrishnan2025omnidraft,
  title     = {{OmniDraft}: A Cross-vocabulary, Online Adaptive Drafter for On-device Speculative Decoding},
  author    = {Ramakrishnan, Ramchalam Kinattinkara and
               Yuan, Zhaocong and Zhuo, Shaojie and Feng, Chen and
               Lin, Yicheng and Su, Chenzheng and Zhang, Xiaopeng},
  booktitle = {Advances in Neural Information Processing Systems},
  volume    = {38},
  year      = {2025}
}

@inproceedings{huang2025specdec,
  title     = {{SpecDec++}: Boosting Speculative Decoding via Adaptive Candidate Lengths},
  author    = {Huang, Kaixuan and Guo, Xudong and Wang, Mengdi},
  booktitle = {Conference on Language Modeling},
  year      = {2025}
}

@inproceedings{zhang2026learning,
  title     = {Learning to Draft: Adaptive Speculative Decoding with Reinforcement Learning},
  author    = {Zhang, Jiebin and Yu, Zhenghan and Wang, Liang and
               Yang, Nan and Yu, Eugene J. and Li, Zheng and
               Song, Yifan and Zhu, Dawei and Zhang, Xingxing and
               Wei, Furu and Li, Sujian},
  booktitle = {International Conference on Learning Representations},
  year      = {2026}
}

@inproceedings{chen2026respec,
  title     = {{ReSpec}: Towards Optimizing Speculative Decoding in Reinforcement Learning Systems},
  author    = {Chen, Qiaoling and Liu, Zijun and Sun, Peng and
               Li, Shenggui and Wang, Guoteng and Liu, Ziming and
               Wen, Yonggang and Feng, Siyuan and Zhang, Tianwei},
  booktitle = {Proceedings of Machine Learning and Systems},
  volume    = {8},
  year      = {2026}
}

@inproceedings{gu2024minillm,
  title     = {{MiniLLM}: Knowledge Distillation of Large Language Models},
  author    = {Gu, Yuxian and Dong, Li and Wei, Furu and Huang, Minlie},
  booktitle = {International Conference on Learning Representations},
  year      = {2024}
}

@inproceedings{agarwal2024onpolicy,
  title     = {On-Policy Distillation of Language Models:
               Learning from Self-Generated Mistakes},
  author    = {Agarwal, Rishabh and Vieillard, Nino and Zhou, Yongchao and
               Stanczyk, Piotr and Ramos Garea, Sabela and Geist, Matthieu and
               Bachem, Olivier},
  booktitle = {International Conference on Learning Representations},
  year      = {2024}
}

@inproceedings{ko2024distillm,
  title     = {{DistiLLM}: Towards Streamlined Distillation for Large Language Models},
  author    = {Ko, Jongwoo and Kim, Sungnyun and Chen, Tianyi and Yun, Se-Young},
  booktitle = {Proceedings of the 41st International Conference on Machine Learning},
  series    = {Proceedings of Machine Learning Research},
  volume    = {235},
  pages     = {24872--24895},
  year      = {2024},
  publisher = {PMLR}
}

@misc{li2026rethinkingopd,
  title         = {Rethinking On-Policy Distillation of Large Language Models:
                   Phenomenology, Mechanism, and Recipe},
  author        = {Li, Yaxuan and Zuo, Yuxin and He, Bingxiang and
                   Zhang, Jinqian and Xiao, Chaojun and Qian, Cheng and
                   Yu, Tianyu and Gao, Huan-ang and Yang, Wenkai and
                   Liu, Zhiyuan and Ding, Ning},
  year          = {2026},
  eprint        = {2604.13016},
  archivePrefix = {arXiv},
  primaryClass  = {cs.LG}
}

@article{fu2026rethinking,
  title={Rethinking on-policy distillation of large language models ii: One training example},
  author={Fu, Zixuan and He, Bingxiang and Zuo, Yuxin and Huang, Haohuan and Zhang, Jinqian and Xiao, Ruhang and Qian, Cheng and Luo, Qinyu and Gao, Huan-ang and Wang, Yudong and others},
  journal={arXiv preprint arXiv:2609.04172},
  year={2026}
}

@misc{sheng2026tokens,
  title         = {1\% of Tokens Can Be Enough:
                   On Gradient Estimation in On-Policy Distillation},
  author        = {Sheng, Huanxin and Ye, Zhiling and Wang, Haonan and
                   Wang, Jian and Gu, Jinjie and Kang, Jian},
  year          = {2026},
  eprint        = {2609.24432},
  archivePrefix = {arXiv},
  primaryClass  = {cs.LG}
}

@article{qwen3,
  title   = {Qwen3 Technical Report},
  author  = {Yang, An and Li, Anfeng and Yang, Baosong and Zhang, Beichen
             and Hui, Binyuan and Zheng, Bo and Yu, Bowen and Gao, Chang
             and Huang, Chengen and Lv, Chenxu and Zheng, Chujie
             and Liu, Dayiheng and Zhou, Fan and Huang, Fei and Hu, Feng
             and Ge, Hao and Wei, Haoran and Lin, Huan and Tang, Jialong
             and Yang, Jian and Tu, Jianhong and Zhang, Jianwei
             and Yang, Jianxin and Yang, Jiaxi and Zhou, Jing
             and Zhou, Jingren and Lin, Junyang and Dang, Kai and Bao, Keqin
             and Yang, Kexin and Yu, Le and Deng, Lianghao and Li, Mei
             and Xue, Mingfeng and Li, Mingze and Zhang, Pei and Wang, Peng
             and Zhu, Qin and Men, Rui and Gao, Ruize and Liu, Shixuan
             and Luo, Shuang and Li, Tianhao and Tang, Tianyi and Yin, Wenbiao
             and Ren, Xingzhang and Wang, Xinyu and Zhang, Xinyu
             and Ren, Xuancheng and Fan, Yang and Su, Yang and Zhang, Yichang
             and Zhang, Yinger and Wan, Yu and Liu, Yuqiong and Wang, Zekun
             and Cui, Zeyu and Zhang, Zhenru and Zhou, Zhipeng and Qiu, Zihan},
  journal = {arXiv preprint arXiv:2505.09388},
  year    = {2025}
}

@article{cobbe2021gsm8k,
  title   = {Training Verifiers to Solve Math Word Problems},
  author  = {Cobbe, Karl and Kosaraju, Vineet and Bavarian, Mohammad
             and Chen, Mark and Jun, Heewoo and Kaiser, Lukasz
             and Plappert, Matthias and Tworek, Jerry and Hilton, Jacob
             and Nakano, Reiichiro and Hesse, Christopher
             and Schulman, John},
  journal = {arXiv preprint arXiv:2110.14168},
  year    = {2021}
}

@misc{codealpaca,
  author       = {Chaudhary, Sahil},
  title        = {Code Alpaca: An Instruction-following LLaMA Model
                  for Code Generation},
  year         = {2023},
  publisher    = {GitHub},
  journal      = {GitHub repository},
  howpublished = {\url{https://github.com/sahil280114/codealpaca}}
}

@misc{vicuna2023,
  title  = {Vicuna: An Open-Source Chatbot Impressing GPT-4
            with 90\%* ChatGPT Quality},
  author = {Chiang, Wei-Lin and Li, Zhuohan and Lin, Zi and Sheng, Ying
            and Wu, Zhanghao and Zhang, Hao and Zheng, Lianmin
            and Zhuang, Siyuan and Zhuang, Yonghao and Gonzalez, Joseph E.
            and Stoica, Ion and Xing, Eric P.},
  year   = {2023},
  month  = mar,
  url    = {https://lmsys.org/blog/2023-03-30-vicuna/}
}

@article{jin2021medqa,
  title     = {What Disease Does This Patient Have?
               A Large-Scale Open Domain Question Answering Dataset
               from Medical Exams},
  author    = {Jin, Di and Pan, Eileen and Oufattole, Nassim
               and Weng, Wei-Hung and Fang, Hanyi and Szolovits, Peter},
  journal   = {Applied Sciences},
  volume    = {11},
  number    = {14},
  pages     = {6421},
  year      = {2021},
  publisher = {MDPI},
  doi       = {10.3390/app11146421}
}

@inproceedings{wang2023selfinstruct,
  title     = {Self-Instruct: Aligning Language Models with Self-Generated Instructions},
  author    = {Wang, Yizhong and
               Kordi, Yeganeh and
               Mishra, Swaroop and
               Liu, Alisa and
               Smith, Noah A. and
               Khashabi, Daniel and
               Hajishirzi, Hannaneh},
  booktitle = {Proceedings of the 61st Annual Meeting of the Association for Computational Linguistics (Volume 1: Long Papers)},
  pages     = {13484--13508},
  year      = {2023},
  publisher = {Association for Computational Linguistics},
  doi       = {10.18653/v1/2023.acl-long.754}
}

@inproceedings{xu2024wizardlm,
  title     = {WizardLM: Empowering Large Pre-Trained Language Models to Follow Complex Instructions},
  author    = {Xu, Can and
               Sun, Qingfeng and
               Zheng, Kai and
               Geng, Xiubo and
               Zhao, Pu and
               Feng, Jiazhan and
               Tao, Chongyang and
               Lin, Qingwei and
               Jiang, Daxin},
  booktitle = {International Conference on Learning Representations},
  year      = {2024}
}

@inproceedings{xu2025magpie,
  title     = {Magpie: Alignment Data Synthesis from Scratch by Prompting Aligned LLMs with Nothing},
  author    = {Xu, Zhangchen and
               Jiang, Fengqing and
               Niu, Luyao and
               Deng, Yuntian and
               Poovendran, Radha and
               Choi, Yejin and
               Lin, Bill Yuchen},
  booktitle = {International Conference on Learning Representations},
  year      = {2025}
}

@inproceedings{chen2024m3,
  title={M3-embedding: Multi-linguality, multi-functionality, multi-granularity text embeddings through self-knowledge distillation},
  author={Chen, Jianlyu and Xiao, Shitao and Zhang, Peitian and Luo, Kun and Lian, Defu and Liu, Zheng},
  booktitle={Findings of the association for computational linguistics: ACL 2024},
  pages={2318--2335},
  year={2024}
}

@article{zheng2024sglang,
  title={Sglang: Efficient execution of structured language model programs},
  author={Zheng, Lianmin and Yin, Liangsheng and Xie, Zhiqiang and Sun, Chuyue and Huang, Jeff and Yu, Cody H and Cao, Shiyi and Kozyrakis, Christos and Stoica, Ion and Gonzalez, Joseph E and others},
  journal={Advances in neural information processing systems},
  volume={37},
  pages={62557--62583},
  year={2024}
}

@inproceedings{SpecForge,
  title={SpecForge: A Flexible and Efficient Open-Source Training Framework for Speculative Decoding},
  author={Li, Shenggui and Wang, Chao and Zhu, Yikai and Wang, Yubo and Yin, Fan and Shi, Shuai and Chen, Yefei and Dong, Xiaomin and Chen, Qiaoling and Pan, Jin and Li, Ji and Zhang, Yineng and Yu, Lei and Wen, Yonggang and Tsang, Ivor and Zhang, Tianwei},
  booktitle={Proceedings of the 43rd International Conference on Machine Learning},
  pages={71081--71095},
  year={2026}
}

\newpage
\appendix


\section{Notation}
\label{app:notation}

Table~\ref{tab:notation} summarizes the notation used
throughout the paper. In particular, \(N\) and \(R\)
describe prompt--response allocation, while \(B\) and
\(U\) distinguish constructed trajectories from their
presentations during training.

\begin{table*}[h]
\centering
\small
\begin{tabular}{ll}
\toprule
Symbol & Meaning \\
\midrule
\(p_T\), \(q_\theta\), \(\theta_0\) & frozen target, drafter, released drafter \\
\(\mathcal{S}=\{x_1,\ldots,x_K\}\) & real seed prompts, \(K\le16\) \\
\(y^\ast(x)\) & greedy target response to \(x\) \\
\(\ell_{\mathrm{draft}}\) & drafter training loss (D-PACE unless stated otherwise) \\
\(N\), \(R\) & distinct prompts in a set, responses per prompt \\
\(B\), \(U\) & distinct trajectories, trajectory presentations in training \\
\(\tau\), \(\Delta\tau\) & mean acceptance length, its gain over \(\theta_0\) \\
Recovery &
\(\Delta\tau/\Delta\tau_{\textsc{Real-1024}}(U)\),
relative to the \(1{,}024\)-real-prompt reference at the same \(U\) \\
\(g_a\) & unit-normalized drafter-loss gradient for trajectory \(a\) at \(\theta_0\) \\
\(\rho_w\), \(\rho_b\) & mean gradient cosine within one prompt, between prompts \\
\(u\), \(v_x\), \(e_a\) & domain-shared, prompt-specific, trajectory-specific components \\
\(m_i\), \(n\) & trajectories of prompt \(i\), \(n=\sum_i m_i\) \\
\(f\), \(f_\infty(N)\) & domain-shared gradient fraction and its infinite-response limit \\
\bottomrule
\end{tabular}
\caption{Notation.}
\label{tab:notation}
\end{table*}

\section{Gradient Correlation Measurement}
\label{app:rho}

\paragraph{Gradients and estimator.}
Gradients are taken at \(\theta_0\) over every trainable drafter parameter, using the loss, tokenization, target hidden states, and maximum length used in training. We normalize each per-trajectory gradient to unit length so that the
correlation statistic reflects gradient direction rather than gradient
magnitude. For a group of \(n\) unit gradients, the mean pairwise cosine follows from a running sum,
\begin{equation}
\hat\rho
=
\frac{1}{n(n-1)}
\sum_{a\neq b}\langle g_a,g_b\rangle
=
\frac{\left\|\sum_a g_a\right\|^2-n}{n(n-1)}.
\end{equation}
Each run checks this estimate against an explicit Gram matrix of four gradients.

\paragraph{Groups.}
Each quantity uses four disjoint groups of \(n=64\) trajectories. For \(\rho_w\), each group contains \(64\) responses to one prompt sampled at temperature \(0.7\), with one prompt per group, taken from the \(16\times64\) arm. For \(\rho_b\), each group contains \(64\) distinct pool prompts, never evaluation prompts, with one independently sampled target response per prompt at the same temperature. Thus, the within- and between-prompt correlations used in the main analysis share the same response-generation distribution.

Table~\ref{tab:rho_full} reports means and standard deviations over groups. As a robustness check, we also measure \(\rho_b\) using greedy target responses. The resulting \(f_\infty(16)\) changes by at most \(0.06\) and preserves the ordering across domains.

\begin{table*}[h]
\centering
\small
\setlength{\tabcolsep}{4pt}
\begin{tabular}{lccccc}
\toprule
Domain & \(\rho_w\) & \(\rho_b\) & \(\rho_b^{\mathrm{greedy}}\) &
\(f_\infty(16)\) & \(f_\infty^{\mathrm{greedy}}(16)\) \\
\midrule
CodeAlpaca & \(0.455\pm0.163\) & \(0.022\pm0.006\) & \(0.028\pm0.002\) & 0.45 & 0.51 \\
GSM8K      & \(0.419\pm0.056\) & \(0.041\pm0.007\) & \(0.044\pm0.007\) & 0.63 & 0.65 \\
MedQA      & \(0.318\pm0.086\) & \(0.109\pm0.004\) & \(0.149\pm0.008\) & 0.89 & 0.93 \\
\bottomrule
\end{tabular}
\caption{Gradient correlations at \(\theta_0\), mean \(\pm\) standard deviation over four groups of \(64\). The main analysis uses matched \(T=0.7\) responses for both \(\rho_w\) and \(\rho_b\); greedy between-prompt correlations are reported as a robustness check.}
\label{tab:rho_full}
\end{table*}

\paragraph{Target-controlled committed states.}
\begin{proposition}
\label{prop:states}
Under greedy lossless verification, the committed sequence for a prompt \(x\) is the target's greedy decode \(y^\ast(x)\) for every drafter parameter \(\theta\). Hence, the committed prefixes are determined by \(x\) and the target and are independent of the drafter's proposals.
\end{proposition}

\begin{proof}
Verification accepts a drafted token only when it equals the target's argmax at that position and otherwise commits the target argmax. By induction, every committed prefix is therefore a prefix of \(y^\ast(x)\).
\end{proof}

Under sampled lossless verification, the committed trajectory is no longer deterministic given \(x\), but its distribution remains \(p_T(\cdot\mid x)\) rather than being induced by the drafter~\citep{leviathan2023fast,chen2023speculative}. This distinction is consistent with Draft-OPD's observation that target-assisted generation follows target-controlled trajectories, motivating it to recover draft-induced training signal through verification errors~\citep{lei2026draftopd}.

\paragraph{Hierarchical gradient model.}
We decompose each unit-normalized trajectory gradient as
\begin{equation}
g_a=u+v_{x(a)}+e_a,
\end{equation}
where $u$ is domain-shared, $v_x$ is prompt-specific,
and $e_a$ is trajectory-specific. We treat $u$ as fixed
and assume $\mathbb{E}[v_x]=\mathbb{E}[e_a]=0$,
uncorrelated prompt-specific components across distinct
prompts, and vanishing cross-level inner products in
expectation. For an unseen prompt with an independent
prompt-specific component, only $u$ is shared in
expectation.

For $N$ prompts with $m_i$ trajectories each and
$n=\sum_i m_i$, define $f$ as the ratio of shared-component
squared norm to the expected squared norm of the aggregate
gradient:
\begin{equation}
f=\frac{n^2\rho_b}{D},
\label{eq:f}
\end{equation}
where
\begin{equation}
\begin{aligned}
D={}&n(1-\rho_w)
+(\rho_w-\rho_b)\sum_i m_i^2\\
&+n^2\rho_b.
\end{aligned}
\end{equation}

\paragraph{Derivation.}
Under the decomposition,
$\|u\|^2=\rho_b$,
$\mathbb{E}\|v_x\|^2=\rho_w-\rho_b$,
and $\|g_a\|=1$.
Thus, two gradients from the same prompt have expected
inner product $\rho_w$, while gradients from different
prompts have expected inner product $\rho_b$.
Summing the diagonal, within-prompt, and between-prompt
terms yields
\begin{equation}
\mathbb{E}\left\|\sum_a g_a\right\|^2=D,
\end{equation}
establishing Eq.~\eqref{eq:f}.

For equal allocation $m_i=m$ and $n=Nm$,
\begin{equation}
f(N,m)=
\frac{N\rho_b}{
\rho_w+(N-1)\rho_b+(1-\rho_w)/m
}.
\label{eq:f_uniform}
\end{equation}
As $m\to\infty$, this approaches
$f_\infty(N)$ in Eq.~\eqref{eq:shared_fraction_limit}.
For fixed $m$, $f(N,m)\to1$ as $N\to\infty$.

\paragraph{Validation.}
We fit a monotone isotonic map from \(f\) to recovery using the one-response arms \(N\in\{1,4,16,64,256,1024\}\), and apply it to held-out allocations combining multiple prompts with repeated responses. The predicted ranking matches the measured ranking with Spearman \(0.92\) on GSM8K and \(1.00\) on MedQA, and reproduces the observed saturation as the number of responses per prompt increases.

\paragraph{Scope.}
The hierarchical model characterizes aggregate
gradient correlations at the initial drafter
parameters $\theta_0$. Its mapping to downstream
recovery is calibrated empirically and does not
model the full optimization trajectory.
Accordingly, $f_\infty(N)$ characterizes the
model-implied fraction of shared gradient energy,
rather than a bound on adaptation performance.
Prompt-specific gradients may also contribute
to generalization as training progresses.

\section{Acceptance Length by Trajectory Replay}
\label{app:replay}

\paragraph{Definition.}
For a held-out prompt \(x\) with greedy target response \(y^\ast=y^\ast(x)\), we run the drafter under teacher forcing on the full sequence \((x,y^\ast)\). At every response position \(p\), the drafter proposes a block of \(b-1\) tokens from the target hidden states of the prefix, exactly as at serving time, and \(\hat{k}(p)\) is the number of leading proposed tokens that agree with \(y^\ast\). We then replay the verification chain from the first response position,
\begin{equation}
p_{j+1}=p_j+1+\hat{k}(p_j),
\end{equation}
until the end of the response, and define the acceptance length of the response as the mean of \(1+\hat{k}(p_j)\) along the chain. \(\tau(\theta)\) is the mean over held-out responses in a domain.

\paragraph{Why replay is exact up to numerics.}
By Proposition~\ref{prop:states}, greedy lossless serving commits \(y^\ast\) regardless of the drafter's proposals. Each verification step therefore starts from a prefix of \(y^\ast\), sees the same target hidden states as teacher forcing on \(y^\ast\), and accepts exactly \(\hat{k}(p_j)\) tokens. Replay and serving can differ only through numerical effects such as batching and kernel choice, which may change a near-tied argmax.

\paragraph{Validation against serving.}
We serve the released drafter with SGLang on \(64\) held-out responses (\(16{,}892\) positions) and record the number of accepted tokens at every verification step. The accepted-token distributions over \(\{0,\ldots,15\}\) from replay and serving differ by \(1.90\) percentage points in total variation, with a largest single-bin deviation of \(0.66\) points. The mean number of accepted \emph{draft} tokens per verification step is
\(4.95\) under replay and \(4.90\) under serving, corresponding to mean
acceptance lengths of \(5.95\) and \(5.90\), respectively. By contrast, scoring every position independently, which ignores the verification chain, has a \(14.2\)-percentage-point total-variation discrepancy from serving because serving revisits difficult positions more often than a uniform sweep. The replay chain is therefore necessary.

\paragraph{Agreement between adapted drafters.}
The speed measurements of Table~\ref{tab:main} also record the serving
acceptance length of every adapted drafter (training run~0), on the same
evaluation prompts. Serving and replay gains agree to within \(0.044\) for
every drafter, and rank the eight training sets identically on GSM8K and
MedQA (Spearman \(\rho=1.00\)) and nearly so on CodeAlpaca (\(\rho=0.97\)).
The gap between composition and \textsc{Real-1024} measured by serving is
\(+0.034\), \(+0.054\), \(+0.001\), and \(-0.011\) on GSM8K, CodeAlpaca,
ShareGPT, and MedQA, against \(+0.032\), \(+0.066\), \(+0.006\), and \(-0.005\)
by replay of the same checkpoints. On ShareGPT, where all prompt-expansion
methods lie within \(0.03\) of one another,
their ranking is less stable (\(\rho=0.69\)).

\paragraph{Use in this paper.}
Replay allows every adaptation run to be scored on the same responses without invoking a serving engine, and every comparison is paired by response. Confidence intervals are paired bootstrap intervals over held-out responses. Wall-clock speedups of the final drafters are measured by serving (Section~\ref{sec:experiments}).

\paragraph{Lossless serving validation.}
We compare target-only greedy decoding, target-only
decoding with token log-probabilities enabled, and
DFlash speculative decoding using fresh SGLang
engines on one H800 GPU (batch size \(1\), at most
\(1{,}024\) new tokens).
The generated token sequences match exactly on
all tested prompts: \(256/256\) on GSM8K and
\(240/240\) on MedQA.
This directly validates output equivalence for
the tested DFlash serving configurations.


\section{Composition Details}
\label{app:prompts}

\paragraph{Instruction.}
Each request shows the two sampled seeds in random order and uses the following template, where the bracketed fields depend on the domain (Table~\ref{tab:prompt_fields}).

\begin{quote}\small\ttfamily
Here are 2 example questions from the same domain:\\[2pt]
1. \{seed A\}\\[2pt]
2. \{seed B\}\\[2pt]
Infer the underlying skills these examples represent. Write ONE new \{NAME\} in the same domain that combines different concepts or reasoning patterns from them, but is not a paraphrase of any single example.\{FORMAT\} \{DIRECTIVES\}\{OUTPUT\}
\end{quote}

\begin{table}[h]
\centering
\small
\begin{tabular}{lp{0.62\columnwidth}}
\toprule
Domain & \{NAME\}, \{FORMAT\}, \{OUTPUT\} \\
\midrule
GSM8K & grade-school math word problem, no format line, ``Output only the new problem, with no solution, no answer and no preamble.'' \\
CodeAlpaca & programming instruction, no format line, ``Output only the new instruction, with no solution, no code answer and no preamble.'' \\
ShareGPT & user message to a chat assistant, no format line, ``Output only the new message, with no answer and no preamble.'' \\
MedQA & USMLE-style clinical vignette multiple-choice question, ``It must end with `Options:' and four options labelled A-D, in the same format.'', ``Output only the new question and its options, with no answer, no explanation and no preamble.'' \\
\bottomrule
\end{tabular}
\caption{Domain-specific fields of the composition instruction.}
\label{tab:prompt_fields}
\end{table}

\paragraph{Variation directives.}
\{DIRECTIVES\} holds one or two sentences drawn at random from a list of ten per domain, which spreads generations apart without changing the domain. Examples for GSM8K are ``Change which quantity the question asks for.'', ``Add one extra reasoning step.'' and ``Set it in a workplace or business context.'' For CodeAlpaca they include ``Change the programming language (for example Python, JavaScript, Java, C++ or SQL).'' and ``Ask to explain, fix or refactor a short given code snippet instead of writing new code.'' The full lists are released with the code. The single-seed and seed-free variants use the same directive lists.

\paragraph{Generation.}
Prompts are sampled from the target with temperature \(1.0\), top-\(p\)
\(0.95\), at most \(400\) new tokens, and thinking disabled.
Seeds longer than \(700\) characters are truncated inside the request.
Pairs are drawn uniformly from the \(\binom{K}{2}\) unordered seed pairs.
For the default \(K=16\) setting, the \(6{,}144\)-request generation pool
therefore uses each of the \(120\) possible pairs about \(51\) times on
average. Repeated draws of the same pair differ through both the sampled
variation directives and target sampling.

\paragraph{Cleaning and filters.}
We strip a leading label such as ``New problem:'' and cut any solution or
answer that the target appended after the prompt. A generated prompt is
discarded if (i) it is shorter than \(8\) or longer than \(2{,}000\)
characters, or (ii) it equals a seed or an earlier generated prompt after
lower-casing and whitespace normalization. Held-out evaluation prompts are
never used during data construction.

\paragraph{Responses.}
The target answers each retained prompt by greedy decoding with at most
\(2{,}048\) new tokens, using its own chat template with thinking disabled.
A trajectory is kept if the response ends with an end-of-turn token and
contains at least \(24\) tokens; the same response-validity rule is applied
to real prompts. Across domains, approximately \(95\%\) of composition
requests pass the prompt and response checks. For the default setting, we
generate a pool of \(6{,}144\) requests and retain the first
\(B=4{,}096\) usable trajectories in generation order, without any
additional selection.

\paragraph{Cost.}
Generation is performed offline and in large batches. A pool of
\(6{,}144\) composition requests, including greedy target responses, takes
about \(15\) minutes on a single H800 GPU. Approximately \(95\%\) of the
requests pass the validity checks, providing more than enough usable
trajectories for the default \(B=4{,}096\) adaptation set. This is less
wall-clock time than training the drafter on the resulting adaptation set.

\section{Algorithm}
\label{app:algorithm}

\begin{algorithm}[h]
\caption{Pairwise composition: data construction and adaptation}
\label{alg:method}
\begin{algorithmic}[1]
\REQUIRE frozen target \(p_T\), drafter \(q_{\theta_0}\), seeds \(\mathcal{S}=\{x_1,\ldots,x_K\}\), experience budget \(B\), optimization budget \(U\)
\STATE \(\widetilde{\mathcal{D}}\leftarrow[\,]\), \(\mathcal{P}\leftarrow\mathcal{S}\) \COMMENT{prompts seen so far, for deduplication}
\WHILE{\(|\widetilde{\mathcal{D}}|<B\)}
  \STATE draw \(\{x_i,x_j\}\subset\mathcal{S}\) uniformly, an order, and one or two directives \(a\)
  \STATE \(\tilde x\leftarrow\mathrm{clean}\bigl(\mathcal{C}_T(\cdot\mid x_i,x_j,a)\bigr)\)
 \IF{\(8\le|\tilde x|\le2000\) \AND \(\tilde x\notin\mathcal{P}\)}
    \STATE \(\mathcal{P}\leftarrow\mathcal{P}\cup\{\tilde x\}\)
    \STATE \(\tilde y\leftarrow y^\ast(\tilde x)\) \COMMENT{greedy target response}
    \IF{\(\tilde y\) ends with end-of-turn \AND \(|\tilde y|\ge24\) tokens}
      \STATE append \((\tilde x,\tilde y)\) to \(\widetilde{\mathcal{D}}\)
    \ENDIF
  \ENDIF
\ENDWHILE
\STATE train \(q_\theta\) from \(\theta_0\) on \(\widetilde{\mathcal{D}}\) with \(\ell_{\mathrm{draft}}\) for \(U\) trajectory presentations
\RETURN \(q_\theta\)
\end{algorithmic}
\end{algorithm}

\noindent\textbf{Implementation.}
Algorithm~\ref{alg:method} describes the logical procedure.
In practice, generation is batched: for the default
\(B=4{,}096\), we issue \(6{,}144\) composition requests,
apply validity checks, generate target responses in batches,
and retain the first \(4{,}096\) usable trajectories
in generation order, without ranking or selection.

\begin{table*}[h]
\centering
\small
\setlength{\tabcolsep}{4pt}
\begin{tabular}{llccccc}
\toprule
Domain & Data & Set 1 & Set 2 & Set 3 & Set 4 & Mean \\
\midrule
GSM8K & 16 seeds only & $-0.185$ & $-0.291$ & $-0.298$ & $-0.174$ & $-0.237$ \\
      & + composition & $+0.893$ & $+0.883$ & $+0.835$ & $+0.824$ & $+0.859$ \\
      & recovery      & 100\% & 99\% & 94\% & 93\% & 97\% \\
\midrule
MedQA & 16 seeds only & $-0.268$ & $-0.271$ & $-0.266$ & $-0.259$ & $-0.266$ \\
      & + composition & $+0.325$ & $+0.344$ & $+0.320$ & $+0.332$ & $+0.330$ \\
      & recovery      & 99\% & 105\% & 98\% & 101\% & 101\% \\
\bottomrule
\end{tabular}
\caption{Four disjoint random draws of 16 seeds. Gain in acceptance length
over the released drafter at \(U=4{,}096\), mean of two training runs;
recovery relative to 1,024 real prompts. Set 1 is the draw used in
Table~\ref{tab:main}.}
\label{tab:seedset}
\end{table*}

\section{Seed-Set Robustness}
\label{app:seedset}

Table~\ref{tab:seedset} repeats the central comparison with four disjoint
random draws of \(16\) seeds on GSM8K and MedQA, regenerating the composed
data from each draw with the same procedure. In all eight draws the seeds
alone lower acceptance length, and composition reaches \(93\%\)--\(105\%\)
of the real-prompt reference. Set 1 is used in Table~\ref{tab:main} and
has the highest composition gain among the
four GSM8K seed sets; averaged over draws, composition recovers
\(97\%\) on GSM8K and \(101\%\) on MedQA.

\begin{table*}[h]
\centering
\small
\setlength{\tabcolsep}{4pt}
\begin{tabular}{llcccc}
\toprule
Domain & Training set & Exact & \(J_8\ge0.5\) & Max \(J_8\) & Mean max \(J_8\) \\
\midrule
GSM8K      & Real 1,024        & 0 & 0 & 0.27 & 0.050 \\
           & Composed 4K / 16K / 32K & 0 & 0 & 0.17 / 0.22 / 0.25 & 0.051 / 0.053 / 0.053 \\
CodeAlpaca & Real 1,024        & 0 & 0 & 0.39 & 0.114 \\
           & Composed 4K / 16K / 32K & 0 & 0 & 0.28 / 0.33 / 0.33 & 0.072 / 0.072 / 0.071 \\
ShareGPT   & Real 1,024        & 0 & 1 & 0.77 & 0.012 \\
           & Composed 4K / 16K & 0 & 0 & 0.04 / 0.04 & 0.012 / 0.012 \\
MedQA      & Real 1,024        & 0 & 0 & 0.39 & 0.095 \\
           & Composed 4K / 16K & 0 & 0 & 0.20 / 0.21 & 0.092 / 0.093 \\
\bottomrule
\end{tabular}
\caption{Post-hoc overlap audit between adaptation prompts and held-out
evaluation prompts. Exact denotes identical normalized text; \(J_8\) is the
character \(8\)-gram Jaccard similarity to the closest evaluation prompt.
No composed prompt reaches \(J_8\ge0.5\).}
\label{tab:contamination}
\end{table*}

\section{Post-hoc Evaluation-Set Contamination Audit}
\label{app:contamination}

The adaptation-data construction procedure never accesses held-out evaluation
prompts. After all training sets are constructed, we perform a post-hoc audit
for possible benchmark contamination. We compare every training prompt with
the evaluation prompts after lower-casing and whitespace normalization, using
both exact matching and character \(8\)-gram Jaccard similarity.

As a reference, we apply the same audit to the \(1{,}024\) real training
prompts, which are drawn independently from the same source datasets.
Table~\ref{tab:contamination} shows no exact match or pair with
\(J_8\ge0.5\) for any composed set; the largest similarity of any composed
prompt to an evaluation prompt is \(0.33\). The mean nearest-evaluation
similarity of composed prompts is comparable to or lower than that of the
real training prompts. The only pair above \(0.5\) involves a real ShareGPT
training prompt (\(J_8=0.77\)), a near-duplicate already present in the
original dataset.

\begin{table*}[h]
\centering
\small
\begin{tabular}{lcc}
\toprule
Selection of 4,096 from about 12,000 composed prompts & \(\Delta\tau\) & Recovery \\
\midrule
Random subset (mean of two)                      & \(+0.901\) & \(101\%\) \\
\(k\)-center, response features                  & \(+0.927\) & \(104\%\) \\
\(k\)-center, prompt hidden states               & \(+0.929\) & \(105\%\) \\
\(k\)-center, BGE-M3 prompt embedding            & \(+0.921\) & \(104\%\) \\
\bottomrule
\end{tabular}
\caption{Selection before and after response generation on GSM8K (\(U=4{,}096\), averaged over two independent optimization runs). Recovery is relative to 1,024 real prompts.}
\label{tab:preselect}
\end{table*}

\section{Selecting Before Generating Responses}
\label{app:preselect}

Selection in Section~\ref{sec:simple} uses target hidden states over the response, so every candidate must be answered first. Since the response is the expensive half of generation, we also test \(k\)-center selection on features that exist before any response is generated: the target's hidden states over the prompt alone, and a BGE-M3 embedding~\citep{chen2024m3} of the prompt text. Table~\ref{tab:preselect} shows that both
prompt-based representations achieve results
comparable to response-feature selection, with
only modest gains over random sampling.

\begin{figure*}[t]
\centering
\includegraphics[width=2\columnwidth]{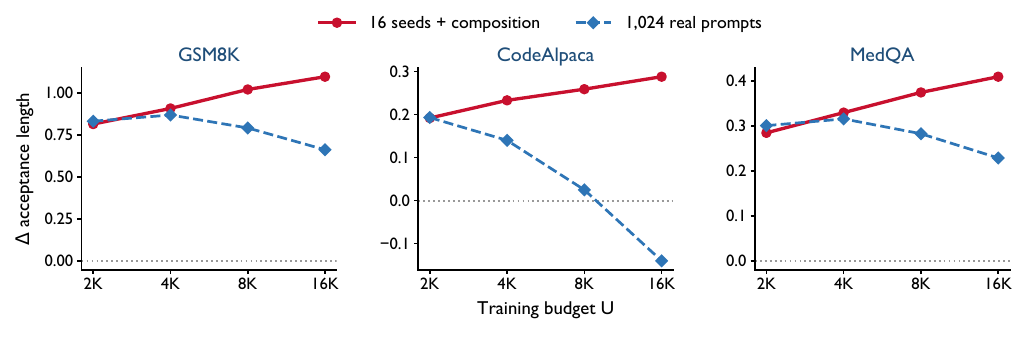}
\caption{
\textbf{Scaling with expanded prompt support.}
Acceptance-length gain \(\Delta\tau\) as the optimization budget \(U\)
increases for pairwise composition from \(16\) real seeds and for continued
training on the fixed \textsc{Real-1024} set. Points are averaged over two
independent optimization runs. Composition continues to improve across all
three domains, whereas repeatedly reusing the fixed real-prompt set saturates
and eventually degrades.
}
\label{fig:scaling}
\end{figure*}

\section{Additional Scaling Results}
\label{app:scaling}

Figure~\ref{fig:scaling} compares pairwise composition with continued
optimization on the fixed \(1{,}024\)-real-prompt reference as the training
budget \(U\) increases. For composition, each optimization run uses a pool of
\(16{,}384\) trajectories generated from the same \(16\) real seeds. The pool
is randomly shuffled before training, and intermediate checkpoints are
evaluated at increasing values of \(U\). In contrast,
\textsc{Real-1024} repeatedly reuses the same \(1{,}024\) real
prompt--response trajectories as the optimization budget grows. All points
are averaged over two independent optimization runs.

The composition curves continue to improve throughout the measured range on
GSM8K, CodeAlpaca, and MedQA. The fixed real-prompt reference instead peaks
earlier and then declines with continued optimization. The effect is
particularly pronounced on CodeAlpaca, where prolonged training on the fixed
real set eventually performs below the released drafter, while composition
continues to improve. GSM8K and MedQA show the same qualitative separation.
These results are consistent with the analysis in Section~\ref{sec:diagnosis}:
once prompt support is fixed, further optimization repeatedly revisits the
same prompt-conditioned directions, whereas expanding the prompt set continues
to provide additional adaptation experience.

The intermediate \(U=4{,}096\) composition checkpoint in
Figure~\ref{fig:scaling} is not identical to the standalone \(4{,}096\)-budget
run reported in Table~\ref{tab:main}. The main-table run uses the first
\(4{,}096\) usable composed trajectories in generation order, whereas the
scaling run first shuffles the full \(16{,}384\)-trajectory pool and therefore
consumes a different \(4{,}096\)-trajectory subset before reaching that
checkpoint. Small differences between the two results therefore reflect
adaptation-set sampling rather than a change in the training protocol.

\paragraph{Serving speedup at the extended budget.}
At \(U=16{,}384\), composition achieves serving
speedups of \(4.65\times\), \(3.67\times\),
\(2.33\times\), and \(2.72\times\) on GSM8K,
CodeAlpaca, ShareGPT, and MedQA, respectively,
compared with \(4.35\times\), \(3.41\times\),
\(2.26\times\), and \(2.64\times\) for continued
training on \textsc{Real-1024}.

\section{Adaptation Data Statistics}
\label{app:budget}

Table~\ref{tab:budget} reports the number of
distinct prompts and mean target-response length
for each adaptation set. All methods use
\(U=4{,}096\) trajectory presentations in the
default comparison.

\begin{table*}[h]
\centering
\small
\setlength{\tabcolsep}{3pt}
\begin{tabular}{lcccc}
\toprule
& GSM8K & CodeAlpaca & ShareGPT & MedQA \\
\midrule
16 seeds                 & 16 / 261   & 16 / 393   & 16 / 936    & 16 / 711 \\
16 seeds \(\times\) 64   & 16 / 253   & 16 / 396   & 16 / 882    & 16 / 713 \\
Seed-free                & 4096 / 205 & 4096 / 457 & 4096 / 1037 & 4096 / 596 \\
Magpie                   & 4096 / 243 & 4096 / 460 & 4096 / 824  & 4096 / 813 \\
Self-Instruct            & 4096 / 219 & 4096 / 753 & 4096 / 1153 & 4096 / 637 \\
Evol-Instruct            & 4096 / 404 & 4096 / 836 & 4096 / 1095 & 4096 / 670 \\
Ours                  & 4096 / 331 & 4096 / 650 & 4096 / 1202 & 4096 / 675 \\
\textsc{Real-1024}       & 1024 / 257 & 1024 / 326 & 1024 / 764  & 1024 / 650 \\
\bottomrule
\end{tabular}
\caption{Number of distinct prompts and mean
target-response length (tokens) in each
adaptation set, reported as count / length.}
\label{tab:budget}
\end{table*}

\section{Comparison at Matched Response-Token Budgets}
\label{app:tokmatch}

The default comparison fixes the number of trajectory presentations
\(U\). Composed responses are longer than real ones, so at \(U=4{,}096\)
composition sees \(1.04\)--\(1.99\times\) as many response tokens as
\textsc{Real-1024} (Appendix~\ref{app:budget}). Here we control for
this difference by matching response-token exposure.

\paragraph{Protocol.}
\textsc{Real-1024} at \(U=4{,}096\) presents each of its \(1{,}024\) real
trajectories four times. Let \(T\) be the total number of response tokens
it sees. For composition, we take the composed trajectories in generation
order and keep the shortest prefix whose cumulative response-token count
reaches \(T\). We train on this prefix with each trajectory presented once,
using the same optimizer, learning rate, batch size, objective, and
evaluation protocol as in the main experiments. The final trajectory may
cause a small overshoot of \(T\). Matching response-token exposure controls
for differences in training volume, although exact compute may still
differ due to prompt lengths, sequence-length distributions, and the
number of optimizer steps. Results are averaged over two training runs.

\begin{table*}[t]
\centering
\small
\setlength{\tabcolsep}{4pt}
\begin{tabular}{lcccccc}
\toprule
& \multicolumn{2}{c}{Matched budget} & & \multicolumn{2}{c}{Composition} & \\
\cmidrule(lr){2-3}\cmidrule(lr){5-6}
Domain & Tokens (M) & Composition \(U\) & 16 seeds & token-matched & \(U=4{,}096\) & \textsc{Real-1024} \\
\midrule
GSM8K      & 1.05 & 3{,}267 & \(-0.185\) & \(+0.862\) (97\%)  & \(+0.893\) & \(+0.889\) \\
CodeAlpaca & 1.34 & 1{,}959 & \(-0.893\) & \(+0.160\) (86\%)  & \(+0.261\) & \(+0.186\) \\
ShareGPT   & 3.13 & 2{,}574 & \(-0.271\) & \(+0.142\) (105\%) & \(+0.155\) & \(+0.135\) \\
MedQA      & 2.66 & 3{,}951 & \(-0.268\) & \(+0.320\) (98\%)  & \(+0.325\) & \(+0.328\) \\
\bottomrule
\end{tabular}
\caption{\textbf{Composition at equal response tokens.} Gain \(\Delta\tau\)
over the released drafter, mean of two training runs; recovery relative to
\textsc{Real-1024} in parentheses. The token-matched run trains on composed
trajectories in generation order, each once, until it has seen as many
response tokens as \textsc{Real-1024} at \(U=4{,}096\).}
\label{tab:tokmatch}
\end{table*}

\paragraph{Results.}
At equal response tokens, composition from \(16\) seeds matches adaptation
with \(1{,}024\) real prompts (Table~\ref{tab:tokmatch}). It recovers
\(97\%\) and \(98\%\) of the real-prompt gain on GSM8K and MedQA, slightly
exceeds it on ShareGPT (\(105\%\)), and reaches \(86\%\) on CodeAlpaca, while
the seeds alone degrade the drafter in every domain. The gain is therefore
not a product of longer training sequences.

\paragraph{Where extra tokens help.}
Matching response tokens largely removes the CodeAlpaca
margin observed in Table~\ref{tab:main}. At \(U=4{,}096\),
composition sees about twice the response tokens of
\textsc{Real-1024} and leads it by \(+0.074\).
At matched response-token budgets, the CodeAlpaca
advantage is no longer observed: composition achieves
\(+0.160\), compared with \(+0.186\) for
\textsc{Real-1024} (Table~\ref{tab:tokens}).
However, additional tokens from repeatedly training
on fixed prompts do not yield the same benefit.
Doubling the training budget of \textsc{Real-1024}
to \(U=8{,}192\) lowers its gain from \(+0.186\)
to \(+0.025\) on CodeAlpaca and from \(+0.889\)
to \(+0.791\) on GSM8K
(Figure~\ref{fig:scaling}).
Together, these results support the importance
of expanding prompt support rather than merely
increasing token exposure on a fixed prompt set.

\paragraph{Generation cost.}
Matching response-token budgets does not account for the
one-off cost of constructing the adaptation data. Composition
additionally spends target inference on generating prompts and
responses, about \(15\) minutes on one H800 for a
\(6{,}144\)-request pool (Appendix~\ref{app:prompts}).
\textsc{Real-1024} instead requires \(1{,}024\) real in-domain
prompts, which a new deployment does not have; the comparison
concerns what can be achieved from only \(16\) real seeds.

\section{Objective Robustness Results}
\label{app:objectives}

Table~\ref{tab:objectives} examines whether the benefit of
prompt composition depends on the drafter training objective.
We compare CE, reverse KL, Draft-OPD, and D-PACE across
three domains. Composition improves acceptance length
over seed-only adaptation in all 12 objective--domain
combinations. Notably, the improvement persists under
Draft-OPD, which incorporates verification-derived training
signals. On GSM8K, its acceptance-length gain increases
from \(+0.018\) to \(+0.536\). These results suggest that
expanding prompt support addresses a data limitation
that is not specific to a particular training objective.

\begin{table*}[t]
\centering
\small
\setlength{\tabcolsep}{5pt}
\begin{tabular}{lccccccccc}
\toprule
& \multicolumn{3}{c}{GSM8K}
& \multicolumn{3}{c}{CodeAlpaca}
& \multicolumn{3}{c}{ShareGPT} \\
\cmidrule(lr){2-4}
\cmidrule(lr){5-7}
\cmidrule(lr){8-10}
Objective
& Seeds & Composition & \(\Delta_{\mathrm{comp}}\)
& Seeds & Composition & \(\Delta_{\mathrm{comp}}\)
& Seeds & Composition & \(\Delta_{\mathrm{comp}}\) \\
\midrule
CE
& $-0.055$ & $+0.583$ & $+0.638$
& $-0.356$ & $+0.057$ & $+0.413$
& $-0.207$ & $+0.059$ & $+0.266$ \\

Reverse KL
& $-0.026$ & $+0.420$ & $+0.446$
& $-0.319$ & $-0.079$ & $+0.240$
& $-0.173$ & $+0.059$ & $+0.232$ \\

Draft-OPD
& $+0.018$ & $+0.536$ & $+0.518$
& $-0.040$ & $+0.126$ & $+0.166$
& $-0.010$ & $+0.093$ & $+0.103$ \\

D-PACE
& $-0.185$ & $+0.893$ & $+1.078$
& $-0.893$ & $+0.261$ & $+1.154$
& $-0.271$ & $+0.155$ & $+0.426$ \\
\bottomrule
\end{tabular}

\caption{
Gain in acceptance length over the released drafter (\(\Delta\tau\)) under different drafter objectives at \(U=4{,}096\), averaged over two independent optimization runs.
\textsc{Seeds} trains on the \(16\) real seed prompts, while composition trains on \(4{,}096\) composed trajectories generated from the same seeds.
\(\Delta_{\mathrm{comp}}\) denotes the improvement from replacing the seed-only data with composed experience, i.e., \(\Delta\tau_{\mathrm{comp}}-\Delta\tau_{\textsc{seeds}}\).
Composition improves all \(12/12\) objective--domain pairs, showing that its benefit is complementary to the choice of drafter objective.
}
\label{tab:objectives}
\end{table*}

\section{Selection versus Random Sampling}
\label{app:selection}

Composition produces more usable prompts than the training budget consumes.
We test whether choosing \emph{which} \(4{,}096\) prompts to train on
matters, using a pool of about \(12{,}000\) composed prompts (two composition
draws from the same \(16\) seeds, exact duplicates removed).

\paragraph{Representations.}
Each candidate trajectory is represented in one of two ways, neither of which
uses held-out data: \emph{feat.}, the target model's hidden states (the layers
the drafter reads) averaged over the response; and \emph{grad.}, a
\(65{,}536\)-dimensional count sketch of the drafter's loss gradient on the
trajectory at the released parameters \(\theta_0\). Vectors are
\(\ell_2\)-normalized, and \(m\) denotes the mean of the \(16\) real seeds in
the same space.

\paragraph{Rules.}
Two families encode opposite hypotheses about what a good adaptation set is.
\emph{Alignment rules} prefer candidates that resemble the seeds:
\emph{align + decorrelate} keeps candidates whose cosine to \(m\) is above
the pool median and then greedily adds the candidate least correlated with
those already selected; \emph{match seed mean} greedily maximizes the cosine
between the sum of the selected vectors and \(m\).
\emph{Coverage rules} ignore the seeds and spread the selection over the
pool: \emph{facility location} greedily maximizes
\(\sum_{j}\max_{i\in S}\operatorname{sim}(j,i)\) over all candidates \(j\),
so that every candidate has a close selected neighbor; \emph{k-center}
repeatedly adds the candidate farthest from the selected set.

\paragraph{Protocol.}
Every rule selects \(4{,}096\) prompts, each prompt is presented once
(\(U=4{,}096\)), and results are averaged over two training runs. We compare
against two independent uniform random subsets of the same pool; the gap
between the two random subsets measures subset-level noise. Before running
the experiment we fixed the criterion that a rule is useful only if it beats
both random subsets by at least \(3\) recovery points, and by more than their
mutual gap, on GSM8K.

\begin{figure}[t]
\centering
\includegraphics[width=\columnwidth]{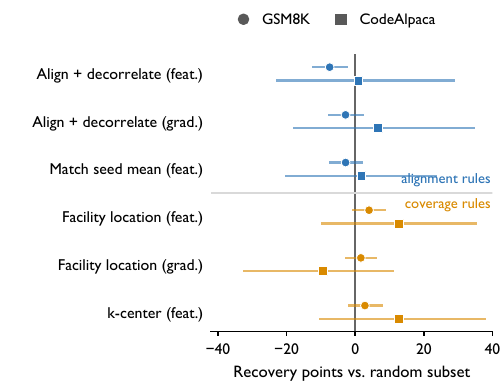}
\caption{Selecting \(4{,}096\) of about \(12{,}000\) composed prompts.
Recovery points relative to the mean of two random subsets of the same pool,
with \(95\%\) paired bootstrap intervals over evaluation prompts. Rules are
defined in Appendix~\ref{app:selection}.}
\label{fig:selection}
\end{figure}

\paragraph{Results.}
No rule meets this criterion (Figure~\ref{fig:selection}). On GSM8K, the
alignment rules fall below random sampling, and the coverage rules are within
noise of it. On CodeAlpaca, every interval spans zero. Additional selection is therefore unnecessary;
our default method retains the first \(4{,}096\)
valid trajectories in generation order,
as in Table~\ref{tab:main}.

\section{Paired Confidence Intervals}
\label{app:ci}

\begin{table*}[t]
\centering
\small
\setlength{\tabcolsep}{4pt}
\begin{tabular}{lcccc}
\toprule
& \multicolumn{2}{c}{Composition, \(U=4{,}096\)}
& \multicolumn{2}{c}{Composition, \(U=16{,}384\)} \\
\cmidrule(lr){2-3}\cmidrule(lr){4-5}
Domain
& \(-\) \textsc{Real-1024} [\(95\%\) CI] & Run 0 / Run 1
& \(-\) \textsc{Real-1024} [\(95\%\) CI] & Run 0 / Run 1 \\
\midrule
GSM8K
& \(+0.004\) \([-0.062, +0.070]\) & \(+0.032\) / \(-0.024\)
& \(\mathbf{+0.207}\) \([+0.137, +0.278]\) & \(+0.235\) / \(+0.178\) \\
CodeAlpaca
& \(\mathbf{+0.074}\) \([+0.007, +0.141]\) & \(+0.066\) / \(+0.082\)
& \(\mathbf{+0.101}\) \([+0.030, +0.172]\) & \(+0.109\) / \(+0.094\) \\
ShareGPT
& \(\mathbf{+0.020}\) \([+0.002, +0.039]\) & \(+0.006\) / \(+0.034\)
& \(\mathbf{+0.027}\) \([+0.007, +0.045]\) & \(+0.016\) / \(+0.037\) \\
MedQA
& \(-0.002\) \([-0.017, +0.013]\) & \(-0.005\) / \(+0.001\)
& \(\mathbf{+0.082}\) \([+0.064, +0.100]\) & \(+0.075\) / \(+0.089\) \\
\bottomrule
\end{tabular}
\caption{
Difference in acceptance-length gain between pairwise
composition and the fixed \textsc{Real-1024} reference
trained at \(U=4{,}096\).
Composition is evaluated at \(U=4{,}096\) (left)
and \(U=16{,}384\) (right), while the reference
budget remains fixed.
Paired \(95\%\) bootstrap intervals resample
held-out evaluation prompts; run-wise differences
are reported separately.
Bold indicates intervals excluding zero.
}

\label{tab:ci}
\end{table*}

For each held-out evaluation prompt, we average
acceptance length across two training runs and
compute the paired difference between methods.
We resample evaluation prompts \(10{,}000\) times
to construct \(95\%\) confidence intervals.
These intervals capture evaluation-prompt
variability but do not fully account for
training-run or synthetic-data generation
variability. Run-wise differences are
reported separately.

\paragraph{Comparison with real prompts.}
At the standard budget of \(U=4{,}096\),
composition from only \(16\) real seeds
matches or exceeds the performance of
the \(1{,}024\)-real-prompt reference
across all four domains
(Table~\ref{tab:ci}, left).

When the training budget increases to
\(U=16{,}384\), composition further improves
and outperforms the fixed \(U=4{,}096\)
real-prompt reference in all four domains,
with paired confidence intervals entirely
above zero (right).

Importantly, matched-budget comparisons
in Appendix~\ref{app:scaling} show that
repeated training on the fixed
\textsc{Real-1024} set instead saturates
or degrades. Together, these results
demonstrate both the data efficiency
and the scaling advantage of expanding
prompt support.

\section{Examples of Composed Prompts}
\label{app:examples}

Table~\ref{tab:examples} shows composed prompts with the two real seeds that
the target saw. Examples are drawn at random from the composition pools used
in Table~\ref{tab:main}, restricted only by length so that they fit on the
page. Text is verbatim; answer options of MedQA questions are omitted
for space.

\begin{table*}[t]
\centering
\small
\renewcommand{\arraystretch}{1.15}
\begin{tabular}{>{\raggedright\arraybackslash}p{0.09\textwidth}>{\raggedright\arraybackslash}p{0.27\textwidth}>{\raggedright\arraybackslash}p{0.27\textwidth}>{\raggedright\arraybackslash}p{0.29\textwidth}}
\toprule
Domain & Seed A & Seed B & Composed prompt \\
\midrule
GSM8K &
Tricia ordered three dozen eggs. She will use 1/4 of them for making crepes,
and 2/3 of the remaining for making cupcakes. How many eggs are left to make
sunny-side-up eggs for breakfast? &
There are 120 crayons in a box. One third of the crayons are new, 20\% are
broken, and the rest are slightly used. How many are slightly used? &
A bakery had 48 pastries. They used 1/6 of them for a morning sale, and 3/8
of the remaining pastries for a lunch event. How many pastries are left for
the evening display? \\
\addlinespace
GSM8K &
Jim buys a package of 20 car washes. Since he bought a package he only has to
pay 60\%. A carwash normally costs 15 dollars. How much did he pay for the
package? &
Leon ordered 3 sets of toy organizers for \$78 per set and 2 gaming chairs for
\$83 each. If there is a delivery fee that is 5\% of the total sales, how much
did Leon pay? &
Maria purchased a bundle of 12 spa treatments at a discounted rate of 75\%. A
regular spa treatment costs \$25. Additionally, she bought 4 yoga mats for
\$18 each and a fitness ball for \$35. There is a 10\% sales tax applied to
the entire purchase. How much did Maria pay in total? \\
\midrule
CodeAlpaca &
Write a Python program to check if a string contains any special characters. &
Create a Python class called ``Person'' with name and age as attributes. &
Implement a function that takes a list of dictionaries representing people and
returns a dictionary grouping them by their age. \\
\addlinespace
CodeAlpaca &
Generate a function to identify prime numbers between 0 and n. &
Design a data structure that can efficiently store unique user IDs and what
type of data structure is this? &
Implement a system that efficiently stores and retrieves unique user session
IDs along with their login timestamps, and provide a method to find all
sessions that occurred within a specific time range. Example input: a list of
session IDs and timestamps like \texttt{[(\textquotedbl user123\textquotedbl, \textquotedbl 2023-10-01T10:00:00Z\textquotedbl),} \texttt{(\textquotedbl user456\textquotedbl, \textquotedbl 2023-10-01T11:30:00Z\textquotedbl)]}. \\
\midrule
ShareGPT &
To get venture capitalists funding on a music vinyl start-up, what steps would
you recommend? &
Write an exam covering cellular respiration &
As a music producer looking to launch a vinyl startup, I want to create a
comprehensive business plan that includes a funding strategy and educational
content on the history of vinyl. How can I structure this plan to attract
venture capital while also developing an exam or quiz to teach consumers about
the cultural and technical aspects of vinyl records? \\
\midrule
MedQA &
A 30-year-old man with Down syndrome \ldots{} bluish-colored lips and digital
clubbing \ldots{} Right heart catheterization shows a right atrial pressure of
32 mmHg. Which of the following is most likely involved in the pathogenesis of
this patient's current condition? &
A 72-year-old man \ldots{} persistent dry cough and worsening shortness of
breath \ldots{} started a new medication to control this arrhythmia about
1 month prior \ldots{} The drug that is most likely responsible for this
patient's symptoms has which of the following mechanisms of action? &
A 68-year-old woman with a history of hypertension and atrial fibrillation
presents to the emergency department with sudden onset of severe dyspnea and
chest pain. \ldots{} Her blood pressure is 85/55 mmHg, heart rate is
110 beats per minute, and oxygen saturation is 88\% on room air. \ldots{}
Which of the following is the most appropriate initial management for this
patient? \\
\bottomrule
\end{tabular}
\caption{Composed prompts and the two real seeds shown to the target, drawn at
random from the composition pools of Table~\ref{tab:main}. MedQA vignettes are
shortened with \ldots{} and their four answer options are omitted.}
\label{tab:examples}
\end{table*}

\paragraph{What composition does.}
Composed prompts usually take the structure of one seed and a second element
from the other: the multi-step fraction structure of the eggs problem applied
to a new setting, or the discounted package of the car-wash problem combined
with the extra items and percentage fee of Leon's order. On CodeAlpaca the
target abstracts both seeds into a new task (a \texttt{Person}-like record and
a grouping operation; storing unique IDs extended with time-range queries).
MedQA compositions keep the vignette and four-option format while moving to a
neighboring clinical topic, here from an arrhythmia drug to arrhythmia
management.

\paragraph{Imperfect compositions.}
Not every output is a faithful or correct combination. Some prompts follow
one seed almost entirely and use the other only loosely: two unrelated
ShareGPT requests, about a PHP mail attachment and the spectrum of heated
metals, produced a request to debug a Python e-mail attachment. Some prompts
are internally inconsistent: one MedQA vignette describes fatigue, weight
gain, and cold intolerance, which suggest hypothyroidism, together with a low
TSH and positive thyroid-stimulating immunoglobulin, which indicate Graves'
disease. Format violations are rare: \(13\) of the \(6{,}144\) MedQA
composition outputs (\(0.2\%\)) do not end in exactly four labelled options,
for example a question with five. We keep such prompts: the filters check only
length and duplication (Appendix~\ref{app:prompts}). A drafter is trained
to predict the target's response to a prompt, and that response is a valid
target trajectory whether or not the prompt itself is well posed.

\end{document}